%% file: main.tex
\documentclass[10pt,twocolumn,letterpaper]{article}

\usepackage{cvpr}              % To produce the CAMERA-READY version
\input{preamble}
\newif\ifmarknew
\marknewtrue    % <- \marknewfalse removes the blue marking

\newcommand{\kept}{\ifmarknew\color{black}\fi} % text kept from the previous version

\definecolor{cvprblue}{rgb}{0.21,0.49,0.74}
\usepackage[pagebackref,breaklinks,colorlinks,allcolors=cvprblue]{hyperref}
\usepackage{booktabs}
\usepackage{multirow}
\usepackage{placeins}
\def\confName{CVPR}
\def\confYear{2027}

\title{TesserOn: Synchronized Multi-View Video Virtual Try-On from a Single Video}

\author{
Xiangyu Sai$^{1}$\thanks{Equal contribution.} \quad
Loc-Phat Truong$^{2,4}$\footnotemark[1] \quad
Hugo Bertiche$^{3}$ \quad
Alberto Garcia-Garcia$^{3}$ \quad
Thabo Beeler$^{3}$ \\
Sergio Orts-Escolano$^{3}$ \quad
Yong Xu$^{1,5}$ \quad
Sergio Escalera$^{2,4}$ \quad
Meysam Madadi$^{2,4}$ \\[6pt]
\normalsize $^{1}$South China University of Technology, Guangzhou, China \quad
\normalsize $^{2}$Universitat de Barcelona, Barcelona, Spain \\
\normalsize $^{3}$Google \quad
$^{4}$Computer Vision Center, Bellaterra, Spain \\
\normalsize $^{5}$Guangdong Provincial Key Laboratory of Multimodal Big Data Intelligent Analysis, Guangzhou, China
}

\begin{document}
% \twocolumn[{%
% \renewcommand\twocolumn[1][]{#1}%
% \maketitle
% \begin{center}
%    \centering
%    \captionsetup{type=figure}
%    \vspace{-5mm}
%    \includegraphics[width=0.8\textwidth]{fig/000_teaser1.png}
%    \caption{Synchronized multi-view video virtual try-on with TesserOn. Given a target garment, a monocular source video, and view-specific NCS-PosMaps, TesserOn jointly generates synchronized try-on videos across viewpoints and time. The observed view undergoes garment editing, while novel views are synthesized. Progressive Spatial--Temporal Rollout enables long-form video generation and full $360^\circ$ viewpoint coverage.}
%    \label{fig:teaser}
% \end{center}%
% }]
% \begingroup
% \renewcommand\thefootnote{\fnsymbol{footnote}}
% \footnotetext[1]{Equal contribution.}
% \endgroup

\maketitle
\input{sec/0_abstract}

\begin{figure}[t]
    \centering
    \includegraphics[width=\columnwidth]{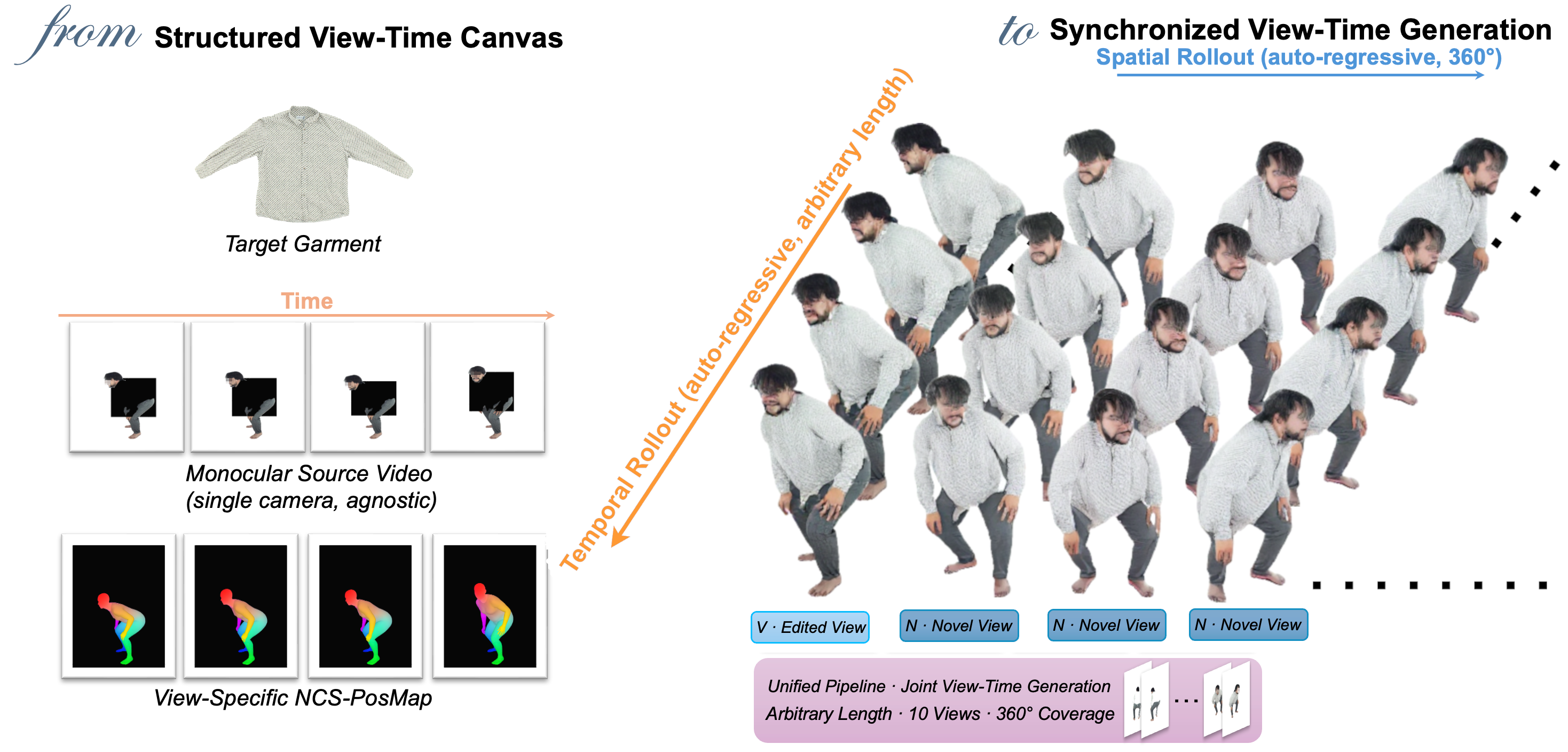}
    \caption{Synchronized multi-view video virtual try-on with TesserOn. Given a target garment, a monocular source video, and view-specific NCS-PosMaps, TesserOn jointly generates synchronized try-on videos across viewpoints and time. The observed view undergoes garment editing, while novel views are synthesized. Progressive Spatial--Temporal Rollout enables long-form video generation and full $360^\circ$ viewpoint coverage.}
    \vspace{-3mm}
    \label{fig:teaser}
\end{figure}

\input{sec/1_intro}
\input{sec/2_related}
\input{sec/3_method}
\input{sec/4_experiments}
\FloatBarrier
\input{sec/5_conclusion}
\FloatBarrier
{
    \small
    \bibliographystyle{ieeenat_fullname}
    \bibliography{main}
}

% WARNING: do not forget to delete the supplementary pages from your submission 
\input{sec/X_suppl}

\end{document}

%% file: sec/0_abstract.tex
%%%%%%%%% ABSTRACT
% The abstract was not in the list of sections to rewrite, but it has been aligned with the
% new introduction (NCS-PosMap and the auto-regressive training are now stated as contributions).
% The previous abstract is kept below, commented out, in case you prefer to restore it.
\begin{abstract}
Judging a garment means seeing it on a moving person from every side. Current virtual try-on (VTON) delivers only part of this: video VTON is tied to the camera that filmed the person, multi-view VTON is frozen in time, and chaining the two lets the errors of the first stage spread to every generated view.
We present \textbf{TesserOn}, which generates synchronized multi-view try-on videos from a monocular video, a garment image, and view-specific body conditions with one unified network.
TesserOn tiles the views of a time instant on a canvas and stacks canvases along time, so that editing the garment in the observed view and synthesizing the unobserved views become a single inpainting problem, solved by a pretrained image DiT without new view or temporal layers.
NCS-PosMap, a new dense body representation, combines invariant anatomical colours with view-dependent normal shading to condition generation and guide correspondence routing in Structured Cross-View Attention (SCVA), without requiring camera parameters as network inputs.
A role-conditioned training scheme with noise-perturbed context enables the network to autoregressively extend its outputs across time and viewpoints spanning $360^\circ$.
Area-weighted flow matching up-weights supervision on the regions to be generated.
As a video VTON model on our ViViD test subset, TesserOn lowers FVD from 74.6 to 47.0 and LPIPS from 0.063 to 0.038 against the best competing result for each metric; on MV-Fashion, the complete TesserOn reduces paired novel-view FVD from 456.0 to 29.7 and LPIPS from 0.112 to 0.055 against a retrained Eevee + MV-Adapter cascade, evaluated across nine generated viewpoints. Code is available at: 
\end{abstract}

%% file: sec/1_intro.tex
\section{Introduction}
\label{sec:intro}

A garment is judged in motion and from all sides: how it drapes when the wearer turns, what the back looks like. Virtual try-on (VTON) does not offer this yet. Image-based methods~\cite{choi2024idmvton,chong2024catvton,jiang2024fitdit} return a single still; video methods~\cite{vivid,catv2ton,magictryon,eevee} add motion, but only as seen by the camera that filmed the person; multi-view methods~\cite{mvvton,robustmvton,vton360} add viewpoints, but for one frozen pose. We address the setting that combines both, \emph{synchronized multi-view video try-on}: from a monocular person video, a garment image, and view-specific body conditions, generate the dressed person over time as seen by a ring of cameras covering $360^\circ$ (\cref{fig:teaser}), an output that can be browsed freely in viewpoint and time.

No existing model generates this output directly. It can be approximated by cascading a video try-on model and a novel-view generator, or by re-rendering an explicit 3D/4D proxy~\cite{wei20253dvton,avatarvton,tryoncrafter}. Such pipelines are one-directional: errors made in the observed view are frozen and copied to every other view, and the unseen sides of the garment are invented without knowledge of how it moves. Yet viewpoint and time are complementary evidence about the same dressed body and should be generated together, which raises three questions. \emph{Architecture}: how can one network generate many views and frames jointly while keeping the garment fidelity of large pretrained image models? \emph{Correspondence}: how does it know which pixels of different views show the same body point, when 2D skeletons are ambiguous under rotation and row-wise cross-view attention~\cite{era3d,mvadapter} assumes rectified cameras? \emph{Scale}: how can a model with a bounded input cover $360^\circ$ and long videos without drifting?

We present \textbf{TesserOn}, which answers each question with one contribution:
\begin{itemize}
    \item \textbf{A unified architecture for multi-view and video.} The views of a time instant are tiled on a canvas and canvases are stacked along time, so that editing the garment in the observed view and synthesizing the unobserved views form one inpainting problem. A pretrained image-inpainting DiT with a single LoRA solves it, without new view or temporal layers.
    \item \textbf{A new body representation, \textit{NCS-PosMap}.} 
    Pose- and view-invariant semantic colours are modulated by normal shading to encode 3D surface orientation.
    One map is both the pose condition and, without camera parameters given to the network, a correspondence field that routes attention to the same body point across views (Structured Cross-View Attention, SCVA).
    \item \textbf{Role-conditioned training and progressive rollout.} Views are trained in three roles (edited, novel, already generated) with noise-perturbed context and an area-weighted flow-matching loss (AWFM). At inference, the network autoregressively extends generated context across time with bounded memory and across viewpoints to close the $360^\circ$ ring.
\end{itemize}

Across multi-view video, multi-view image, and monocular video benchmarks (\cref{sec:experiments}), TesserOn and its spatial/temporal specializations substantially outperform cascaded and single-view baselines: on MV-Fashion~\cite{mvfashion}, TesserOn reduces novel-view FVD from 456.0 to 29.7 and TesserOn-Spatial lowers 3D reconstruction Chamfer distance by 33.9\%, while on a long-horizon ViViD~\cite{vivid} split, TesserOn-Temporal reduces FVD from 74.6 to 47.0. Together, they demonstrate improved garment fidelity and more coherent synthesis across viewpoints and time.

% TesserOn achieves substantial improvements across video and multi-view VTON benchmarks. On ViViD~\cite{vivid}, TesserOn-Temporal reduces FVD from 74.6 to 47.0 and LPIPS from 0.063 to 0.038 with respect to the best competing method on each metric. 
% On MV-Fashion~\cite{mvfashion}, after a full $360^\circ$ rollout, TesserOn reduces paired novel-view LPIPS from 0.112 to 0.055 and FVD from 456.0 to 29.7, while improving PCK@0.05 from 0.835 to 0.930 over the Eevee + MV-Adapter cascade. Furthermore, 3D reconstruction from TesserOn-Spatial's generated views yields a 33.9\% lower Chamfer distance than reconstruction from FitDiT + MV-Adapter cascade's results. These results, together with qualitative comparisons, demonstrate improved garment fidelity and more coherent synthesis across viewpoints and time.

%% file: sec/2_related.tex
\section{Related Work}
\label{sec:related}

\noindent\textbf{Image and video try-on.}
Image try-on evolved from explicit garment warping~\cite{han2018viton,wang2018cpvton,yang2020acgpn} to diffusion models that inject garment features through attention or spatial concatenation~\cite{kim2024stableviton,choi2024idmvton,xu2025ootdiffusion,chong2024catvton,yang2024tpd}, and recently to DiT and flow-matching backbones~\cite{jiang2024fitdit,luan2025mcvton,sai2026modaflow}. Video try-on adds temporal modelling: flow-based propagation~\cite{dong2019fwgan,jiang2022clothformer}, temporal attention and pose-aware adapters~\cite{he2024wildvidfit,wang2024gpdvvto,xu2024tunneltryon,karras2024fashionvdm,li2025dpidm,vivid}, and video DiTs~\cite{zheng2024vitondit,catv2ton,magictryon,eevee,omnitryon}. Longer sequences are handled with overlapping clips, caching, or keyframes~\cite{swifttry,catv2ton,he2026keytailor,dreamvvt}. All these methods output a single camera: the one that filmed the person.

\noindent\textbf{Multi-view and 4D try-on.}
MV-VTON~\cite{mvvton} and Robust-MVTON~\cite{robustmvton} use front and back garment images to dress persons photographed from different viewpoints, and VTON~360~\cite{vton360} targets any-view rendering; they rely on person images in the target views rather than generating unobserved views from one appearance source. Han~\etal~\cite{han2026pose} start from a single frontal image, but in two stages: try-on first, novel views second. For video, 3DV-TON~\cite{wei20253dvton} animates a textured 3D mesh as guidance for a single-view result, AvatarVTON~\cite{avatarvton} dresses an animatable avatar, and TryOnCrafter~\cite{tryoncrafter} re-renders a 4D try-on proxy along new camera trajectories. Other viewpoints are thus reached through a second stage or an explicit 3D/4D intermediate, whose errors can propagate into the generated views. TesserOn generates views and frames directly through a joint denoising network.

% \noindent\textbf{Multi-view and 4D human generation.}
% Multi-view diffusion couples views by joint sampling and cross-view attention~\cite{mvdream,syncdreamer,mvdiffusion,mvinpainter}, sometimes by tiling the views into one image so that a 2D model processes them together~\cite{zero123pp,instant3d}, a layout we adopt. To focus cross-view attention, Era3D~\cite{era3d} and MV-Adapter~\cite{mvadapter} restrict it to image rows, which is valid for the canonical cameras of rendered assets~\cite{objaverse} but not for real capture rigs~\cite{mvfashion}; CorrAdapter~\cite{corradapter} instead mines correspondences from diffusion features. For humans, body models provide the prior~\cite{magicman,meat,pippo}, and multi-view \emph{videos} are generated with camera-conditioned 4D architectures or by alternating denoising over view and time~\cite{human4dit,sv4d2,cat4d,syncammaster,reangleavideo,diffuman4d}. None of these methods edits the garment. On the conditioning side, human generators are driven by 2D skeletons~\cite{animateanyone}, DensePose~\cite{densepose,magicanimate}, or rendered SMPL normal, depth and semantic maps~\cite{champ}. \texttt{NCS-PosMap} differs in that a single map carries a continuous surface identity, constant across views and poses, together with the local surface orientation, so that it acts both as a condition and as a correspondence field that needs no epipolar geometry.
\noindent\textbf{Multi-view and 4D human generation.}
Multi-view diffusion couples views by joint sampling and cross-view attention~\cite{mvdream,syncdreamer,mvdiffusion,mvinpainter}, sometimes tiling views into one image so a 2D model processes them together~\cite{zero123pp,instant3d}, a layout we adopt. To focus cross-view attention, Era3D~\cite{era3d} and MV-Adapter~\cite{mvadapter} restrict it to image rows, which is valid for the canonical cameras of rendered assets~\cite{objaverse} but not for real capture rigs~\cite{mvfashion}; CorrAdapter~\cite{corradapter} instead mines correspondences from diffusion features. For humans, body models provide the prior~\cite{magicman,meat,pippo}, and multi-view \emph{videos} are generated with camera-conditioned 4D architectures or by alternating denoising over view and time~\cite{human4dit,sv4d2,cat4d,syncammaster,reangleavideo,diffuman4d}. None of these methods edits the garment. On the conditioning side, human generators are driven by 2D skeletons~\cite{animateanyone}, DensePose~\cite{densepose,magicanimate}, or rendered SMPL normal, depth and semantic maps~\cite{champ}. \textit{NCS-PosMap} differs in that a single map carries a continuous surface identity, constant across views and poses, alongside local surface orientation, acting both as a condition and a correspondence field without epipolar geometry.

\noindent\textbf{Long and auto-regressive generation.}
Long videos are generated hierarchically or with training-free extensions~\cite{lvdm,phenaki,nuwaxl,freenoise,longdiff}, or auto-regressively from previous outputs~\cite{streamingt2v,fifodiffusion,causvid,magi1,framepack}. The resulting train--test mismatch is reduced by noising the context~\cite{diffusionforcing,magi1} or training on self-generated histories~\cite{selfforcing,rollingforcing}. These methods extend generation along time only. TesserOn applies the same bounded-context principle to both time and viewpoint, with one network and one training scheme.

%% file: sec/3_method.tex
%%%%%%%%% 3. METHOD (new opening, reorganized, terminology defined)
% Organization of this section (changed with respect to the previous version):
%   3.1 Problem formulation (inputs/outputs, view roles, joint objective, terminology)
%   3.2 NCS-PosMap                      (was one paragraph inside 3.1; now its own subsection)
%   3.3 Unified view--time canvas       (was "Shared Spatial--Temporal Representation")
%   3.4 Structured cross-view attention
%   3.5 Training                        (role sampling, noisy context, AWFM; was mixed with inference)
%   3.6 Inference: rollout in time and viewpoint
\begin{figure*}[t]
    \centering
    \includegraphics[width=\textwidth]{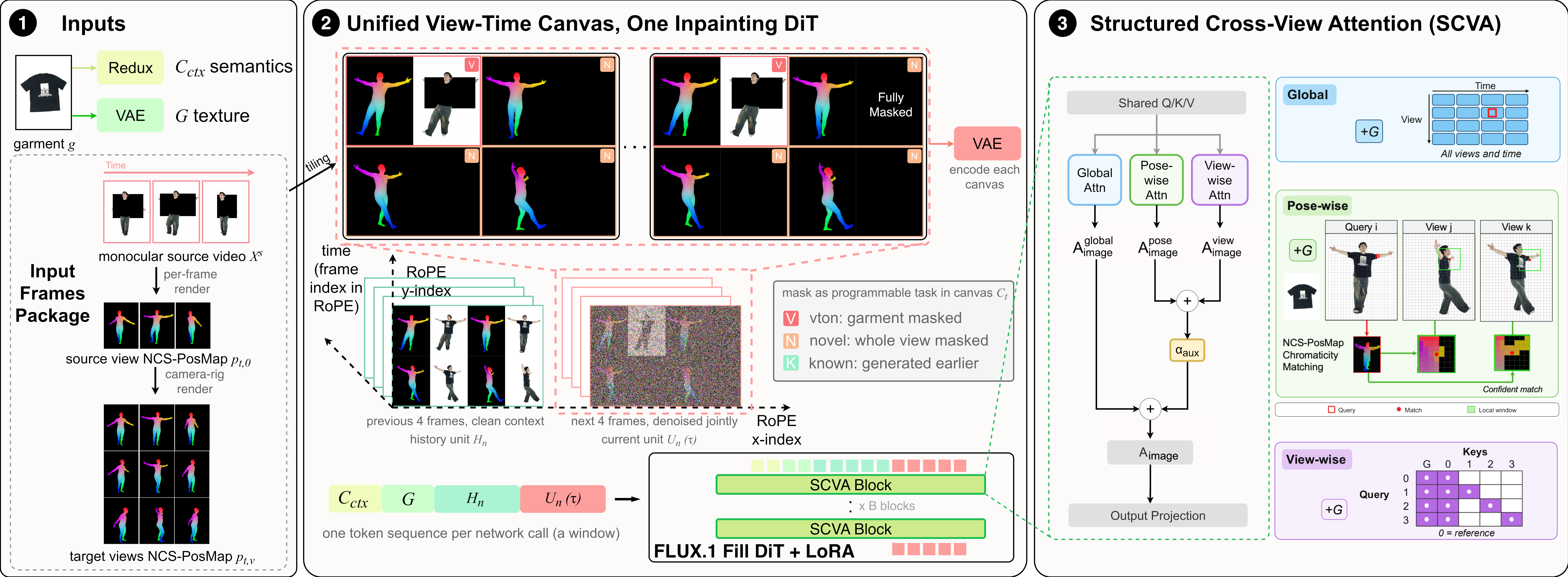}
    \caption{\textbf{Overview of TesserOn.} \textbf{(1)~Inputs:} Garment tokens ($C_{\mathrm{ctx}}$, $G$), a garment-masked source video, and per-view \textit{NCS-PosMap}s. \textbf{(2)~Unified view--time canvas:} Four views per frame are tiled into [body map\,$|$\,person] slots with role masks ($\mathtt{V}$: edited, $\mathtt{N}$: novel, $\mathtt{K}$: known). A LoRA-adapted FLUX.1-Fill DiT jointly denoises the four-frame current unit $U_n(\tau)$ conditioned on historical context $\mathcal{H}_n$ and garment prefixes. \textbf{(3)~Structured Cross-View Attention:} Within each frame, pose-wise chromaticity routing and view-wise reference attention share global $Q/K/V$ projections and fuse residually before the output projection.}
    \vspace{-3mm}
    \label{fig:mvar_arch}
\end{figure*}

\section{Multi-View Video VTON}
\label{sec:method}

% Given a monocular video of a person and an image of a garment, TesserOn generates try-on videos of that person as seen from $M$ synchronized cameras placed around the body. The whole task is solved by one pretrained image-inpainting DiT~\cite{flux} adapted with a LoRA~\cite{lora}; no layer is added for viewpoint or for time (\cref{fig:mvar_arch}). The design follows from three questions. How should the body be described so that one signal both specifies the pose in every view and identifies the same body point across views (\cref{sec:ncs})? How can a single network generate several views and several frames jointly (\cref{sec:representation,sec:attention})? How can a network with a fixed-size input cover the full $360^\circ$ and videos of any length (\cref{sec:training,sec:rollout})? 
% We first state the problem.

Given a monocular video of a person and a garment image, TesserOn generates synchronized try-on videos across $M$ cameras using one LoRA-adapted inpainting DiT~\cite{flux,lora} without new view or temporal layers (\cref{fig:mvar_arch}).
% Following our three questions, we address first \emph{Correspondence} (\cref{sec:ncs}), then \emph{Architecture} (\cref{sec:representation,sec:attention}), and finally \emph{Scale} (\cref{sec:training,sec:rollout}). We first state the problem.

\subsection{Problem Formulation}
\label{sec:formulation}

\noindent\textbf{Inputs and outputs.}
The inputs are a garment image $g$, a source video $\mathcal{X}^s = \{x_t^s\}_{t=0}^{T-1}$ in which the region to be re-dressed is masked (the \emph{garment-agnostic} video), and a body map $p_{t,v}$ for every frame $t$ and every target camera $v \in \{1,\dots,M\}$, collected in $\mathcal{P} = \{p_{t,v}\}$. The body maps are obtained by rendering a per-frame 3D body mesh into the $M$ target camera viewpoints around the subject (\cref{sec:ncs}). They are the only carrier of viewpoint: the network itself receives no camera parameters. The output is a set of $M$ synchronized try-on videos $\hat{\mathcal{Y}}_{1:M}$, where camera $1$ is the source camera.

\noindent\textbf{View roles.}
During generation, a view is in one of three states, which we call \emph{roles}. The \emph{edited view} $\mathtt{V}$ is the source camera: the person is observed and only the garment region has to be generated. A \emph{novel view} $\mathtt{N}$ is unobserved: the whole person has to be generated. A \emph{known view} $\mathtt{K}$ has already been generated and serves as context; this role appears only when the model continues from its own outputs (\cref{sec:rollout}).

\noindent\textbf{Joint objective.}
Let $\mathcal{X}_{\mathrm{vis}}$ denote all observed person pixels (the unmasked part of $\mathcal{X}^s$ and the $\mathtt{K}$ views) and $\mathcal{M}$ the masks that encode the roles. TesserOn samples the edited and the novel views from one joint distribution:
\begin{equation}
\kept
\big(\hat{\mathcal{Y}}_{\mathtt{V}}^{\mathrm{edit}},\, \hat{\mathcal{Y}}_{\mathtt{N}}^{\mathrm{gen}}\big) \sim p_\theta\big(\mathcal{Y}_{\mathtt{V} \cup \mathtt{N}} \;\big|\; \mathcal{X}_{\mathrm{vis}},\, g,\, \mathcal{P},\, \mathcal{M}\big).
\label{eq:joint_objective}
\end{equation}
The edited view and the novel views are projections of the same dressed body, so each constrains the others. 
Unlike a two-stage cascade that samples $\hat{\mathcal{Y}}_{\mathtt{V}}$ before $\hat{\mathcal{Y}}_{\mathtt{N}}$, \cref{eq:joint_objective} co-denoises all unknown regions along one trajectory enabling bidirectional information exchange.
% A two-stage pipeline that samples $\hat{\mathcal{Y}}_{\mathtt{V}}$ first and $\hat{\mathcal{Y}}_{\mathtt{N}}$ afterwards uses this constraint in one direction only: the novel views cannot influence the edited view, and they can inherit its errors. In \cref{eq:joint_objective}, within a network call, all unknown regions are denoised together along the same trajectory, and information flows in both directions.

\noindent\textbf{Terminology.}
% A \emph{canvas} is one image holding $N_c{=}4$ views of the same time instant. A \emph{unit} is four consecutive canvases. A \emph{window} is the input of one network call: one history unit followed by the unit being generated. A \emph{pass} is the generation of the complete video of one group of four cameras.
A \emph{canvas} tiles $N_c{=}4$ views of one frame; a \emph{unit} is four consecutive canvases; a \emph{window} (one network call) pairs a history unit with the unit being generated; and a \emph{pass} generates the full video for one four-camera group.

\subsection{\textit{NCS-PosMap}: a Body Representation for Multi-View Generation}
\label{sec:ncs}
% The body condition must encode view-specific pose and shape while providing anatomical correspondences across views. Existing representations have limitations: 2D skeletons~\cite{animateanyone} lack depth ordering and become ambiguous under rotation; normal and depth maps~\cite{champ} vary across viewpoints; and DensePose~\cite{densepose} uses part-wise coordinates that are discontinuous at part boundaries.
To encode view-specific geometry while preserving cross-view anatomical correspondences, we introduce the \emph{Normal-Shaded Continuous Semantic Position Map} (\textit{NCS-PosMap}), computed from a per-frame SMPL-H mesh~\cite{smplh} rendered into the $M$ target viewpoints in three steps.
We use dataset-provided meshes~\cite{mvfashion} during training and evaluation, and monocularly estimated meshes for in-the-wild inference. \emph{(i)~Continuous semantics.} We place 11 anchors on the rest-pose mesh and assign each a distinct RGB colour. Every vertex receives a blend of the anchor colours, weighted by normalized Gaussians of its geodesic distance to the anchors. The result is a smooth colour field over the surface in which colour identifies the location on the body.
\emph{(ii)~Invariance.} Colours are attached to vertices and therefore move with the mesh: a body point keeps its base colour in every pose, frame, and camera.
\emph{(iii)~Normal shading.} When the mesh is rendered in a view, the three colour channels are multiplied by one scalar, an ambient-plus-diffuse shading term computed from the surface normal relative to the camera. Intensity thus encodes surface orientation and conveys the 3D shape of the body. On the face the factor is fixed to $1$, because the neutral SMPL-H face does not match the subject and its shading would be a misleading cue.

Since shading rescales all channels equally, it changes the intensity of a pixel but not its chromaticity $\bar{p} = p / (p_R + p_G + p_B)$. \textit{NCS-PosMap} therefore factorizes into a pose- and view-invariant identity (chromaticity) and a view-dependent orientation (intensity). The generator is conditioned on the full map, and chromaticity guides cross-view matching without explicit epipolar geometry, which we exploit in \cref{sec:attention}. 
% Details are given in the supplementary material.
% [AUTHOR CHECK] Is the colour field injective in chromaticity? With 11 anchors blended in RGB and intensity
% normalized out, only 2 degrees of freedom remain; two distant body points (e.g. left/right limbs) could share a
% chromaticity. A sentence in the supplementary (how the anchor colours were chosen, a plot of the minimum
% chromaticity distance between non-neighbouring vertices) would pre-empt this reviewer question.

\subsection{Unified View--Time Canvas}
\label{sec:representation}

\noindent\textbf{Backbone.}
We build on \textit{FLUX.1-Fill-dev}, a flow-matching~\cite{flowmatching} DiT for image inpainting. 
The inpainting input concatenates, along channels, the noisy target latent $z_{\tau,t}$, the VAE latent of the known image content $z_t^{\mathrm{src}}$, and the binary mask $m_t$ of the region to generate: $\tilde{z}_{\tau,t} = \mathrm{Concat}_{\mathrm{ch}}(z_{\tau,t}, z_t^{\mathrm{src}}, m_t)$, where $\tau$ is the flow time. The garment $g$ enters through two frozen pathways: \textit{FLUX.1-Redux-dev} context tokens $C_{\mathrm{ctx}}$ for global semantics, and a prefix $G$ of VAE tokens for fine texture.

\noindent\textbf{Views as one inpainting canvas.}
Rather than placing views along the batch dimension and training new cross-view layers, we tile $N_c{=}4$ views of frame $t$ into one canvas~\cite{zero123pp,instant3d}, allowing pretrained self-attention to connect views within the original inpainting formulation, without additional cross-view layers. The canvas is
% The usual way to process several views is to place them along the batch dimension and add cross-view layers, which must then be learned from scratch. We instead tile the $N_c{=}4$ views of frame $t$ into one image, as done for object views in~\cite{zero123pp,instant3d}. This has two advantages. The pretrained self-attention already connects all tokens of all views, so cross-view interaction requires no new layer. And the task becomes exactly the one the backbone was trained for: an image in which some regions are given and the others must be filled in. The canvas is
\begin{equation}
\kept
\begin{aligned}
C_t &= \mathrm{Grid}\big(S_{t,0}, S_{t,1}, S_{t,2}, S_{t,3}\big), \\
S_{t,v} &= \big[p_{t,v} \,\big|\, c_{t,v}\big],
\end{aligned}
\label{eq:spatial_canvas}
\end{equation}
where each \emph{slot} $S_{t,v}$ places the body-map cell $p_{t,v}$ next to the person cell $c_{t,v}$ of the same view; for cells of size $H \times W$, the four slots are arranged $2 \times 2$ into a canvas of size $2H \times 4W$. The role $\sigma_v \in \{\mathtt{V}, \mathtt{K}, \mathtt{N}\}$ of a view is expressed only through the mask of its person cell: for $\mathtt{V}$ the cell contains the garment-agnostic frame $x_t^s$ and the garment region is masked; for $\mathtt{K}$ the cell contains the known image and nothing is masked ($m{=}0$); for $\mathtt{N}$ the cell is empty and fully masked ($m{=}1$). Body-map cells are never masked.

\noindent\textbf{Time as a sequence of canvases.}
Let $Z_t^C$ be the tokens of canvas $C_t$. Four consecutive canvases form the unit $U_n^{\mathrm{mv}} = (Z_{4n}^C, Z_{4n+1}^C, Z_{4n+2}^C, Z_{4n+3}^C)$, and the preceding unit serves as its history $\mathcal{H}_n^{\mathrm{mv}}$. The input of one network call, a window, is the token sequence
\begin{equation}
\kept
\mathcal{Z}_n^{\mathrm{uni}}(\tau) = \big[C_{\mathrm{ctx}};\; G;\; \mathcal{H}_n^{\mathrm{mv}};\; U_n^{\mathrm{mv}}(\tau)\big].
\label{eq:unified_sequence}
\end{equation}
Only the target latents of $U_n^{\mathrm{mv}}(\tau)$ are noised by the flow and predicted; $C_{\mathrm{ctx}}$, $G$, and $\mathcal{H}_n^{\mathrm{mv}}$ serve as conditioning rather than denoising targets. The eight frames of a window are distinguished by position alone: the first axis of FLUX's three-axis RoPE holds the frame index $k \in \{0,\dots,7\}$, and $G$ receives a reserved coordinate ($7.5$) that no frame uses. No temporal layer is added, since the global self-attention of the DiT, which now spans eight canvases, models time. 
%Generating four frames per call and conditioning on a single previous unit keeps the cost of a call constant, whatever the length of the video.
% [AUTHOR CHECK] How do the history tokens enter the channel-packed input (what is in the "noisy latent" channels
% of H, and which timestep do they see)? One clause here would remove an obvious reviewer question.

\subsection{Structured Cross-View Attention}
\label{sec:attention}

% Global self-attention over a window lets every token attend to every token of all views and frames. This is necessary but, in practice, not sufficient: for a token on a sleeve in one view, the few tokens that show the same sleeve in the other views are hidden among a large number of unrelated ones, and the LoRA has to discover this association from limited multi-view data. Existing multi-view models narrow the search by restricting attention to image rows~\cite{era3d,mvadapter}, which presumes horizontal epipolar lines and does not hold for the unrectified cameras of real capture rigs. We add two restricted attention terms, computed within each frame, that tell a token where to look: at the same body point in the other views (pose-wise), and at the reference view (view-wise). We refer to them, together with the global term, as \emph{Structured Cross-View Attention} (SCVA, \cref{fig:mvar_arch}).

Global self-attention connects all views and frames. This is necessary but, in practice, not sufficient: for a token on a sleeve in one view, the few tokens that show the same sleeve in the other views are hidden among a large number of unrelated ones, and the LoRA has to discover this association from limited multi-view data. While row-wise attention~\cite{era3d,mvadapter} narrows this search, its horizontal epipolar assumption breaks on unrectified capture rigs. Within each frame, we therefore add two restricted attention terms, routing each token to the same body point across views (pose-wise) and to the reference view (view-wise). We refer to them, together with the global term, as \emph{Structured Cross-View Attention} (SCVA, \cref{fig:mvar_arch}).

% \begin{figure}[t]
%     \centering
%     \includegraphics[width=\linewidth]{fig/SCVA.png}
%     \caption{\textbf{Structured Cross-View Attention.} Pose-wise attention uses the chromaticity of NCS-PosMap to send each person token to the same body point in the other views, while view-wise attention connects each view to the reference one alongside target garment tokens $G$. Both reuse the projections of the global attention.}
%     \label{fig:attention}
% \end{figure}

\noindent\textbf{Pose-wise attention.}
Consider one frame and let $\mathcal{C}_i$ be the tokens of the person cell of view $i$. The body-map cell and the person cell of a slot are pixel-aligned, so every $q \in \mathcal{C}_i$ has a counterpart at the same location of the body-map cell, to which we assign the chromaticity $\bar{p}_i(q)$ of \textit{NCS-PosMap} at that location. Let $\mathcal{V}_i^{\mathrm{valid}} \subseteq \mathcal{C}_i$ be the tokens that lie on the body. For a body token $q$ of view $i$ and a view $j$, we search view $j$ for the location of most similar chromaticity:
\begin{equation}
q^*_{i \to j}(q) = argmax_{r \in \mathcal{V}_j^{\mathrm{valid}}} \cos\!\big(\bar{p}_i(q),\, \bar{p}_j(r)\big),
\label{eq:match}
\end{equation}
and denote by $s^*_{i \to j}(q)$ the similarity attained (for $j{=}i$, $q^*_{i \to i}(q) = q$).
Because chromaticity encodes body location (\cref{sec:ncs}), $q^*_{i \to j}(q)$ estimates the corresponding anatomical location in view $j$, with similarity indicating matching confidence. We define the tokens of view $j$ that $q$ may attend to as
\begin{equation}
\mathcal{N}_j(q) =
\begin{cases}
\mathcal{W}\big(q^*_{i \to j}(q)\big), & \text{if } q \in \mathcal{V}_i^{\mathrm{valid}} \text{ and } s^*_{i \to j}(q) \ge \gamma_{\mathrm{sim}}, \\
\mathcal{C}_j, & \text{if } q \in \mathcal{V}_i^{\mathrm{valid}} \text{ and } s^*_{i \to j}(q) < \gamma_{\mathrm{sim}}, \\
\mathcal{W}(\tilde{q}_j), & \text{otherwise},
\end{cases}
\label{eq:confidence_gate}
\end{equation}
where $\mathcal{W}(\cdot)$ is a $7 \times 7$ token window in $\mathcal{C}_j$ and $\tilde{q}_j \in \mathcal{C}_j$ is the token at the same cell location as $q$. 
% The three cases read as follows. 
% If the match is confident, $q$ attends to a small neighbourhood of its corresponding point; the window absorbs the discretization of the match and the offset between the body surface and loose clothing. 
% If there is no confident match, typically because the point is occluded in view $j$, we do not guess and let $q$ attend to the whole person cell of view $j$. 
% Background tokens have no body correspondence and attend to a local window around the same cell location in view $j$. 
Confident matches use local windows to tolerate discretization and clothing offsets, while low-confidence matches fall back to the entire person cell. Background tokens attend to local windows at the same spatial location. Within frame $k$, each person token $q \in \mathcal{C}_{k,i}$ then attends to the garment prefix and to its neighbourhoods in all views, $\mathcal{R}_k(q) = G \cup \bigcup_{j=0}^{N_c-1} \mathcal{N}_{k,j}(q)$:
\begin{equation}
A_{\mathrm{image}}^{\mathrm{pose}}(q) = \mathrm{Attn}\big(Q_q,\; K_{\mathcal{R}_k(q)},\; V_{\mathcal{R}_k(q)}\big).
\label{eq:pose_attn}
\end{equation}
% [AUTHOR CHECK] (1) Chromaticity vectors are non-negative, so their cosine similarity is high even for clearly
% different colours (e.g. (1,0.5,0) vs (1,0.8,0) gives 0.978). With gamma_sim = 0.95 the gate may accept most
% matches. If chromaticities are mean-centred (or another distance is used) before the cosine, say so; otherwise
% consider reporting the fraction of tokens falling in each of the three cases.
% (2) P_i was used both for the set of body maps (calligraphic P) and for person tokens; person tokens are now C_i.

\begin{figure}[t]
  \centering
  \includegraphics[width=\linewidth]{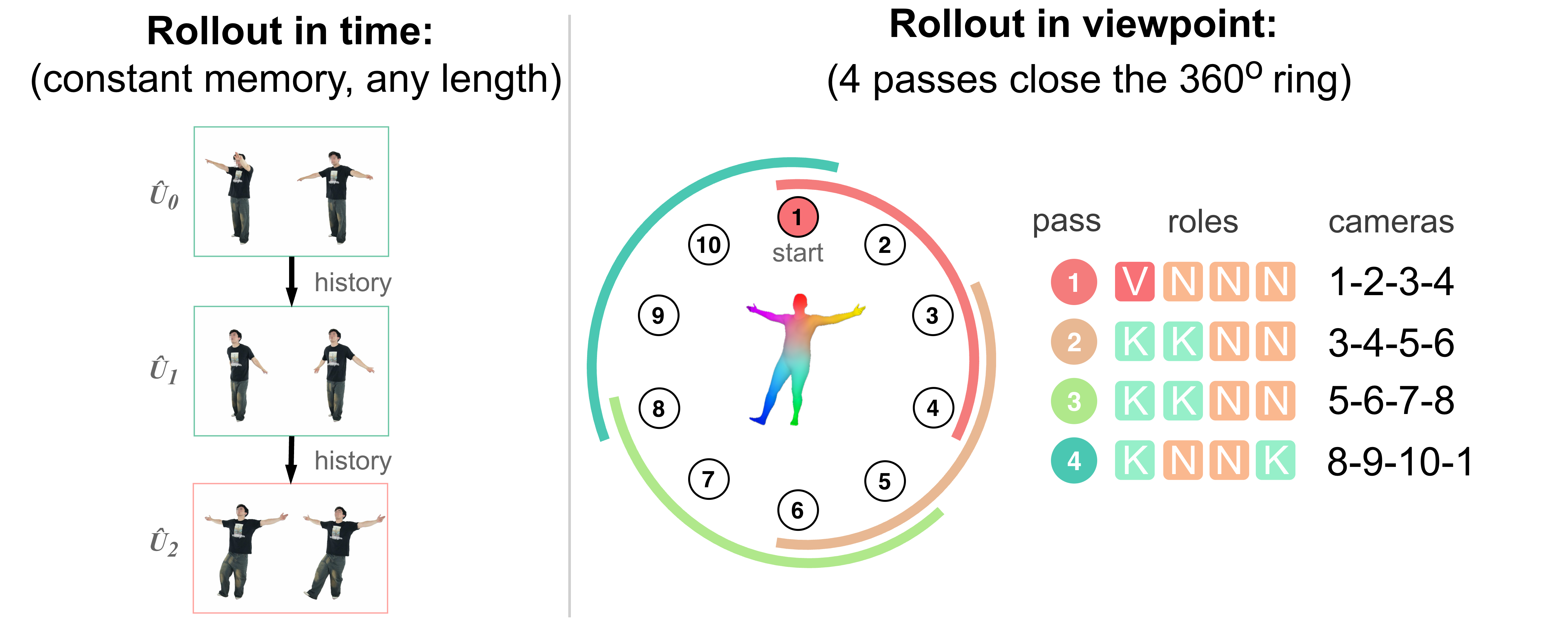}
  \caption{\textbf{Spatial--temporal rollout.}
Left: each generated unit conditions the next. Right: four overlapping passes cover ten cameras and close the $360^\circ$ ring.}
  \vspace{-3mm}
  \label{fig:rollout_schedule}
\end{figure}

\noindent\textbf{View-wise attention.}
Pose-wise attention is local. To complement it, view-wise attention gives every view direct access to the most reliable appearance source of the frame. Slot $0$ always holds a view that is partially or fully given ($\mathtt{V}$ in the first pass, $\mathtt{K}$ afterwards; \cref{fig:rollout_schedule}) and acts as the reference slot. Tokens of $S_{k,0}$ attend to $[G; S_{k,0}]$, and tokens of any other slot $S_{k,i}$ attend to $[G; S_{k,0}; S_{k,i}]$. Garment appearance and person identity thus reach each novel view without competing with the other, still noisy, novel views.

\noindent\textbf{Fusion without new parameters.}
Both terms are computed from the same query, key, and value tensors as the global attention of the block (after RoPE); only the set of keys that each query can see changes. With $A_{\mathrm{image}}^{global}$ the global attention output for image tokens, and $A_{\mathrm{image}}^{view}$ and $A_{\mathrm{image}}^{pose}$ the view-wise and pose-wise outputs, the block computes
\begin{equation}
\kept
\begin{aligned}
A_{\mathrm{image}} &= A_{\mathrm{image}}^{\mathrm{global}} + \alpha_{\mathrm{aux}}\big(A_{\mathrm{image}}^{\mathrm{view}} + A_{\mathrm{image}}^{\mathrm{pose}}\big), \\
A_{\mathrm{context}} &= A_{\mathrm{context}}^{\mathrm{global}},
\end{aligned}
\label{eq:shared_qkv_fusion}
\end{equation}
before the output projection. Each auxiliary term is thus the block's own attention, renormalized over a restricted set of keys. It adds no parameters, and since the projections are shared, the three terms are trained through the same LoRA weights. Their roles are complementary: $A_{\mathrm{image}}^{\mathrm{global}}$ carries global and temporal context across the eight canvases, $A_{\mathrm{image}}^{\mathrm{view}}$ carries appearance from the reference view, and $A_{\mathrm{image}}^{\mathrm{pose}}$ carries point-level correspondence between views.

\subsection{Training}
\label{sec:training}

A single set of LoRA weights is trained for all situations that occur at inference.

\noindent\textbf{Role and history sampling.}
A training sample is a window taken from four cameras of a synchronized clip. Its role pattern is drawn at random: either the start pattern $\mathtt{VNNN}$, in which the first view is edited and three are novel, or a continuation pattern in which some views are given as $\mathtt{K}$ ($\mathtt{KKNN}$, $\mathtt{KNNK}$). With a small probability the history is removed ($\mathcal{H}_n^{\mathrm{mv}} = \mathbf{0}$), which is the situation of the first unit of a video. The network thereby learns video initialization, temporal continuation, and viewpoint expansion.

\noindent\textbf{Noise-perturbed context.}
% At inference, the $\mathtt{K}$ views and the history are outputs of the model, not real images, and contain small errors. A model trained only with clean context would treat these errors as content to preserve, and they would compound along the rollout. 
At inference, generated $\mathtt{K}$ views and history contain small errors that may accumulate during rollout if the model is trained only with clean context. 
%Training on self-generated context~\cite{selfforcing,rollingforcing} addresses this, but requires running the sampler inside the training loop, which is costly for our window size. 
Training on self-generated context~\cite{selfforcing,rollingforcing} mitigates this mismatch but is computationally expensive for our window size.
We use the lighter alternative of corrupting the context~\cite{diffusionforcing,magi1}: with a given probability, Gaussian noise is added to the $\mathtt{K}$ and history images before VAE encoding. The model learns to take structure and appearance from its context without relying on its exact pixel values.

\noindent\textbf{Area-weighted flow matching (AWFM).}
The tokens $\mathcal{U}_{\mathrm{cur}}$ of the current unit are noised as $x_\tau = (1-\tau)x_0 + \tau\epsilon$, and the network predicts the velocity $v^* = \epsilon - x_0$; $G$ and $\mathcal{H}_n^{\mathrm{mv}}$ are not supervised. A large part of every canvas is context whose clean latent is available in the input (body-map cells, $\mathtt{K}$ cells, the unmasked part of $\mathtt{V}$). 
% Predicting it is easy, and a uniform average would be dominated by these tokens; removing them from the loss, however, would let the model degrade the context it is supposed to reproduce. 
Uniform supervision overemphasizes easily reconstructed context tokens, while excluding them risks degrading preserved content.
AWFM keeps all tokens and gives token $u$ the weight $w_u = 2 + m_u$, where $m_u \in [0,1]$ is the fraction of the token covered by the mask. A cosine term additionally penalizes errors in the direction of the predicted velocity, independently of its magnitude:
\begin{equation}
\kept
\begin{aligned}
\mathcal{L} &= \frac{1}{D \sum_{u} w_u} \sum_{u \in \mathcal{U}_{\mathrm{cur}}} w_u \|\hat{v}_u - v^*_u\|_2^2 \\
&\quad + \frac{\lambda_{\mathrm{cos}}}{|\mathcal{U}_{\mathrm{cur}}|} \sum_{u \in \mathcal{U}_{\mathrm{cur}}} \Big(1 - \cos(\hat{v}_u, v^*_u)\Big),
\end{aligned}
\label{eq:loss_total}
\end{equation}
where $D$ is the token feature dimension. In $\mathtt{N}$ views the whole person cell is masked, so all person-image tokens receive equal weights; in $\mathtt{V}$ only the try-on region is up-weighted.

\subsection{Inference: Rollout in Time and Viewpoint}
\label{sec:rollout}

A window covers four cameras and four new frames. Longer videos and more cameras are obtained by applying the same network repeatedly, each time conditioned on what has already been generated.

\noindent\textbf{Rollout in time.}
For a fixed group of four cameras, units are generated in order. Unit $U_n^{\mathrm{mv}}$ is conditioned on the previously generated unit, $\mathcal{H}_n^{\mathrm{mv}} = \hat{U}_{n-1}^{\mathrm{mv}}$, with $\mathcal{H}_0^{\mathrm{mv}} = \mathbf{0}$. 
Fixed-size history bounds per-unit computation and context memory, enabling arbitrary-length video generation.

\noindent\textbf{Rollout in viewpoint.}
A pass generates the complete video of one group of four cameras by temporal rollout (\cref{fig:rollout_schedule}). The first pass applies the pattern $\mathtt{VNNN}$ to the source camera and three neighbours. Each following pass shifts the group along the camera ring so that it overlaps cameras completed earlier; their videos enter as $\mathtt{K}$, and the remaining slots are $\mathtt{N}$. Because a $\mathtt{K}$ video was generated jointly with its neighbours and coherently in time, it hands over both appearance and motion of the garment to the new cameras. The last pass uses the pattern $\mathtt{KNNK}$, with known views at both ends of the group, including the source camera $C_1$: the ring is closed by generating between two known videos, which helps mitigate loop seams. For $M{=}10$ we use an overlap of two cameras, which takes four passes; an overlap of one takes three passes but gives each pass less context, and an overlap of three takes seven (ablation in Supp.). A $T$-frame video over ten cameras therefore requires $4 \lceil T/4 \rceil$ sampling runs.

% \begin{table}[t]
% \kept
% \centering
% \footnotesize
% \setlength{\tabcolsep}{5pt}
% \caption{\textbf{Four-pass $360^\circ$ spatial rollout schedule} across 10 cameras with two reference views per continuation pass.}
% \label{tab:rollout_schedule}
% \begin{tabular}{@{}clll@{}}
% \toprule
% Pass & Cameras & Roles & Reference source \\
% \midrule
% 1 & $C_1, C_2, C_3, C_4$ & \texttt{VNNN} & Source-video context ($C_1$) \\
% 2 & $C_3, C_4, C_5, C_6$ & \texttt{KKNN} & Cameras $C_3, C_4$ from Pass 1 \\
% 3 & $C_5, C_6, C_7, C_8$ & \texttt{KKNN} & Cameras $C_5, C_6$ from Pass 2 \\
% 4 & $C_8, C_9, C_{10}, C_1$ & \texttt{KNNK} & $C_8$ from Pass 3; $C_1$ from Pass 1 \\
% \bottomrule
% \end{tabular}
% \end{table}

%% file: sec/4_experiments.tex
\section{Experiments}
\label{sec:experiments}

% Setup (aim, dataset train eval, eval metrics&protocol, config (hyperparams, gpus) -> 
% chamfer distance 
% We primarily evaluate TesserOn on synchronized multi-view video VTON (\cref{sec:exp_mv_video}), assessing its ability to jointly maintain garment fidelity, cross-view consistency, and temporal coherence. To further examine its spatial and temporal capabilities, we derive task-specific configurations for multi-view image VTON (\cref{sec:exp_mv_image}) and monocular video VTON (\cref{sec:exp_mono_video}), enabling comparisons with established methods in their respective settings. Dataset specifications, evaluation protocols, and baselines are detailed in the corresponding subsections.
\input{table/4_tesseron_quanti}

\input{table/4_tesseron_s_tables}
\input{table/4_video_quanti}
\input{table/4_video_ablation}

We evaluate TesserOn on synchronized multi-view video VTON (\cref{sec:exp_mv_video}), and assess its spatial and temporal specializations on multi-view image VTON (\cref{sec:exp_mv_image}) and monocular video VTON (\cref{sec:exp_mono_video}).

\subsection{Implementation Details}
\label{sec:impl_details}
TesserOn is built upon \textit{FLUX.1-Fill-dev}, with a frozen \textit{FLUX.1-Redux-dev} encoder providing garment context features $C_{\mathrm{ctx}}$ and zeroed text conditioning. We optimize a single LoRA~\cite{lora} (rank $256$, $\alpha = 256$) applied to the DiT attention projections, using Prodigy~\cite{prodigy} on 7 NVIDIA RTX 6000 Ada GPUs with an effective batch size of 7. Unless otherwise specified, we set the correspondence similarity threshold $\gamma_{\mathrm{sim}} = 0.95$, auxiliary attention scale $\alpha_{\mathrm{aux}} = 0.1$, and cosine loss weight $\lambda_{\mathrm{cos}} = 0.2$.

At inference, we use 50 Euler steps without classifier-free guidance~\cite{cfg}. Training resolutions, role/history sampling probabilities, noise perturbation rates ($\sigma = 0.1$), and metric protocols are detailed in the supplementary material.

% [FOR SUPP]
% During training, we sample the initial view-role configuration (\texttt{VNNN}) with probability $0.5$ and known-view-anchored continuation configurations with the remaining probability. We additionally sample zero-history starts ($\mathcal{H}_n^{\mathrm{mv}} = \mathbf{0}$) with probability $0.03$. To improve robustness to imperfect generated context, clean reference RGB inputs are perturbed with Gaussian noise ($\sigma = 0.1$) before VAE encoding, with probabilities of $0.5$ for known-view references and $0.8$ for nonempty temporal histories. At inference, we employ 50 Euler steps for flow-matching sampling without classifier-free guidance~\cite{cfg}.
%%%%%%%%%%%
\begin{figure*}[htpb]
    \centering
    \includegraphics[width=\textwidth]{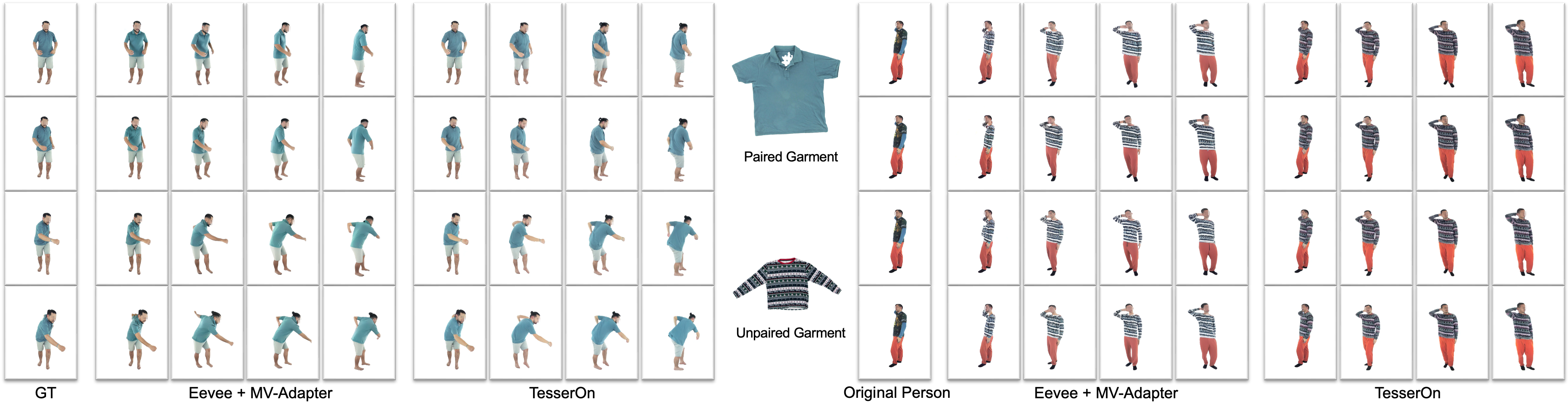}
    \caption{\textbf{Qualitative comparisons on synchronized multi-view video VTON.}
    Paired (left) and unpaired (right) results comparing the cascaded baseline with TesserOn across multiple viewpoints (columns) and consecutive time steps (rows).}
    \vspace{-3mm}
    \label{fig:mvar_qualitative}
\end{figure*}

\subsection{Synchronized Multi-View Video VTON}
\label{sec:exp_mv_video}

\subsubsection{Experimental Setup}
\label{sec:exp_full_setup}

\noindent\textbf{Dataset.}
We conduct experiments on MV-Fashion~\cite{mvfashion}, a synchronized multi-camera fashion video dataset. Our split contains 3,959 training clips and 491 testing clips, with no overlapping samples. Each clip consists of 24 synchronized frames captured from 10 camera viewpoints spanning a full $360^\circ$ viewing range, yielding 1,068,000 frames across all views. 

\noindent\textbf{Baselines.}
As no existing publicly reproducible method directly supports our synchronized multi-view video VTON protocol, we construct a two-stage cascaded baseline using Eevee~\cite{eevee} and MV-Adapter~\cite{mvadapter}. Both models are independently retrained on MV-Fashion with all conditioning inputs required by their original formulations. Eevee first generates the monocular try-on video, whose frames subsequently serve as reference images for MV-Adapter to synthesize novel viewpoints. 
We additionally evaluate two task-specific specializations of TesserOn, denoted \textbf{TesserOn-Temporal} and \textbf{TesserOn-Spatial}, to separately assess its temporal and cross-view generation capabilities.

\noindent\textbf{Evaluation Protocol.}
For MV-Fashion training and evaluation, we render the dataset-provided per-frame SMPL-H meshes into each target camera to obtain NCS-PosMaps, without providing ground-truth target-view RGB appearance to the generator. For in-the-wild inference, these conditions can instead be rendered from geometry estimated from the monocular source video.
All configurations are evaluated on the same test clips, camera setup, and resolution, with TesserOn-Temporal evaluated on the source view and TesserOn-Spatial applied independently to each frame.
% For paired and unpaired garment transfer (\cref{tab:mv_video_quant}), we report SSIM, LPIPS, I3D/ResNeXt video FID (VFID-I, VFID-R), FVD, and PCK@0.05 (metric details in Supp.).
For paired evaluation, we report SSIM, LPIPS, VFID-I, VFID-R, FVD, and PCK@0.05; for unpaired evaluation, we report VFID-I, VFID-R, and PCK@0.05 (Tab.~1; metric details in Supp.).

\subsubsection{Quantitative Results}
\label{sec:exp_full_quant}

As shown in \cref{tab:mv_video_quant}, TesserOn consistently outperforms the cascaded Eevee + MV-Adapter baseline across all metrics under both paired and unpaired settings. For paired VTON views, TesserOn improves SSIM from 0.834 to 0.946 and reduces FVD from 59.248 to 20.476. Across the nine novel views, TesserOn reduces aggregate FVD from 456.025 to 29.745 and improves PCK@0.05 from 0.835 to 0.930. Under unpaired evaluation, TesserOn similarly achieves lower VFID scores and higher structural consistency across both view types. The complete model improves all reported source-view metrics over TesserOn-Temporal and substantially improves video quality over TesserOn-Spatial, although the spatial specialization retains higher PCK. These comparisons support integrating spatial and temporal generation within a unified framework.

\begin{figure}[htbp]
  \centering
  \includegraphics[width=\linewidth]{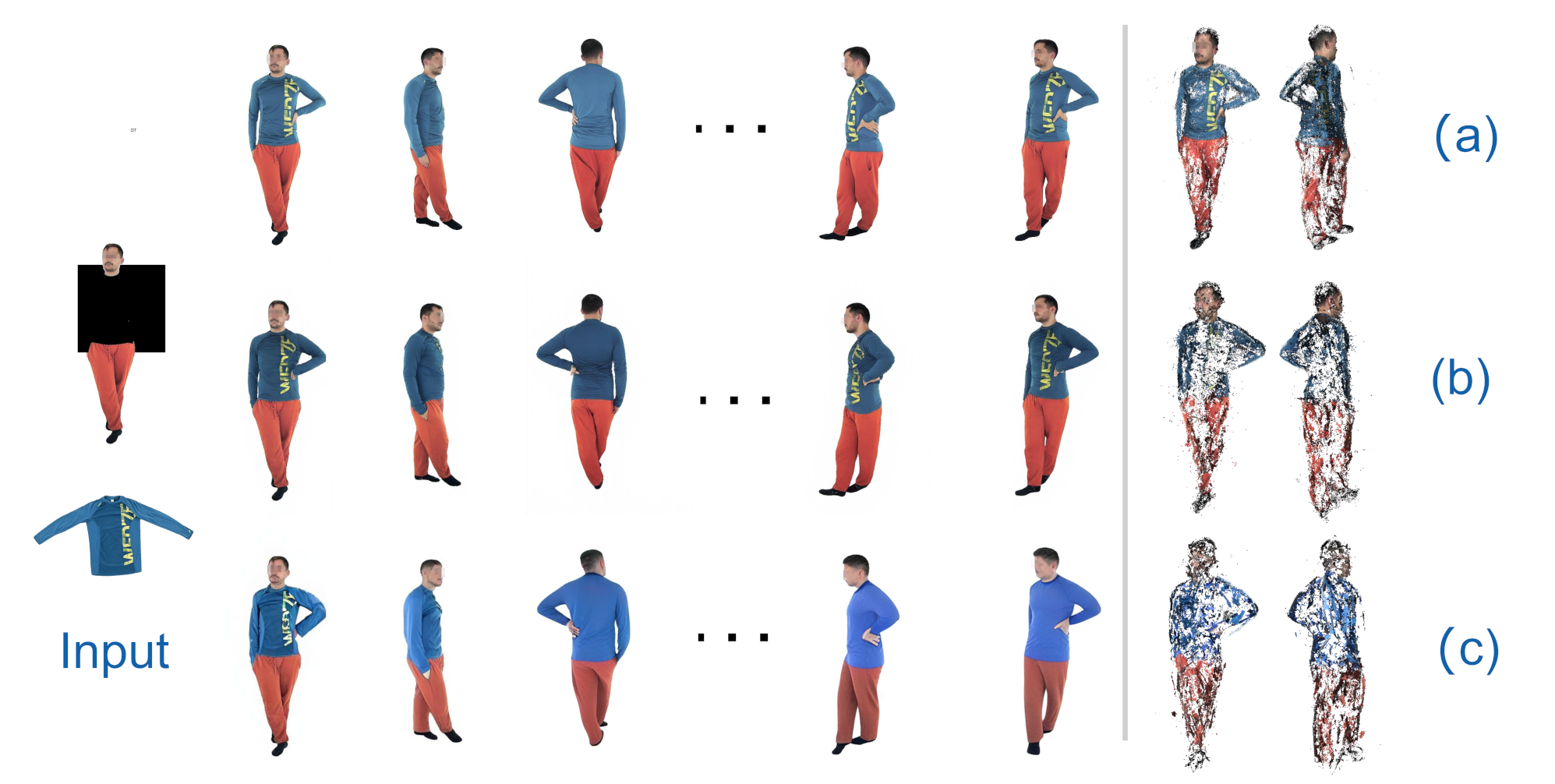}
  \caption{\textbf{Multi-view image VTON over a $360^\circ$ rollout.}
Selected views, including ring closure: (a) ground truth, (b) TesserOn-Spatial, and (c) FitDiT + MV-Adapter. Right: reconstructed point clouds, viewed from front and back. Zoom in for details.}
\vspace{-3mm}
  \label{fig:qual_tesseron_s}
\end{figure}

\subsubsection{Qualitative Results}
\label{sec:exp_full_qual}

As shown in \cref{fig:mvar_qualitative}, TesserOn produces more coherent multi-view videos than the cascaded baseline under both paired and unpaired settings. In paired examples involving large body movements, TesserOn better preserves garment appearance and pose alignment across viewpoints and time. For unpaired try-on with intricate Christmas-themed patterns, TesserOn maintains fine-grained garment details and temporal continuity, reducing the appearance inconsistencies observed in the cascaded results.

% \begin{table}[t]
%     \centering
%     \caption{Evaluation of 3D reconstruction from $360^\circ$ multi-view image VTON.}
%     \vspace{-3mm}
%     \label{tab:3d_reconstruction}
%     \footnotesize
%     \setlength{\tabcolsep}{8pt}
%     \begin{tabular}{lcc}
%         \toprule
%         Method & Chamfer Distance(mm)$\downarrow$ & Volume IOU$\uparrow$ \\
%         \midrule
%         FitDiT + MV-Adapter & 22.24 & 0.4534 \\
%         TesserOn-Spatial & \textbf{14.71} & \textbf{0.6111} \\
%         \bottomrule
%     \end{tabular}
% \end{table}

\subsection{Multi-View Image Virtual Try-On}
\label{sec:exp_mv_image}

\subsubsection{Experiment Setup.}
To isolate spatial generation on static frames, we sample MV-Fashion~\cite{mvfashion} by subject into $8{,}176$ training and $450$ test ten-view sets. We compare TesserOn-Spatial against a FitDiT + MV-Adapter cascade, where FitDiT~\cite{jiang2024fitdit} edits the primary view and MV-Adapter~\cite{mvadapter} (retrained on MV-Fashion) synthesizes the novel views, reporting SSIM, LPIPS, and PCK@0.05 on the VTON view and averaged novel views (3D reconstruction protocol in Supp.).

\subsubsection{Quantitative Results}
\label{sec:exp_mv_image_quant}
\noindent\textbf{Comparison with Existing Methods.}
As shown in \cref{tab:dynamic_comparison}, TesserOn-Spatial outperforms FitDiT + MV-Adapter in both the initial four-view pass and the full $360^\circ$ rollout. In the initial pass, it reduces novel-view LPIPS by 21.1\% and improves PCK@0.05 from 0.902 to 0.947, while also improving primary-view fidelity (0.047 vs.\ 0.059 LPIPS). During spatial rollout, the cascade suffers from accumulated errors with self-generated references, whereas TesserOn-Spatial achieves 0.078 LPIPS and 0.940 PCK@0.05, outperforming even the cascade conditioned on ground-truth references (0.083 and 0.907). In downstream 3D reconstruction 
% (\cref{tab:3d_reconstruction})
, TesserOn-Spatial reduces Chamfer Distance by 33.9\% and improves Volume IoU from 0.453 to 0.611, further supporting substantially stronger 3D geometric consistency across cameras.

\noindent\textbf{Ablation Study.}
\Cref{tab:fidelity-pose} ablates the spatial components of TesserOn-Spatial on the four-view setting. 
Replacing the 2D skeleton of the four-view canvas baseline (B) with NCS-PosMap reduces novel-view LPIPS by 19.6\% (0.092 to 0.074) and raises PCK@0.05 from 0.896 to 0.943, as it resolves depth-ordering and orientation ambiguities. Adding view-wise or pose-wise attention alone degrades the result (0.079 and 0.086 novel-view LPIPS), whereas adding both gives the best SSIM (0.941 / 0.906), LPIPS (0.047 / 0.071), and novel-view PCK@0.05 (0.947): the two terms are complementary, one supplying appearance from the reference view and the other point-level correspondence. Supplementary qualitative ablations illustrate cases where SCVA reduces cross-view inconsistencies and anatomical artifacts.

\subsubsection{Qualitative Results}
\label{sec:exp_mv_image_qual}

\Cref{fig:qual_tesseron_s} shows selected views from a $360^\circ$ rollout. TesserOn-Spatial better preserves garment colour, chest lettering, and the crossed-leg pose, while the cascade exhibits appearance and pose changes toward the end of the rollout. The reconstructed point clouds on the right retain clearer body structure and garment details, consistent with the quantitative reconstruction results. 
% (\cref{tab:3d_reconstruction})

\begin{figure}[htbp]
    \centering
    \includegraphics[width=\columnwidth]{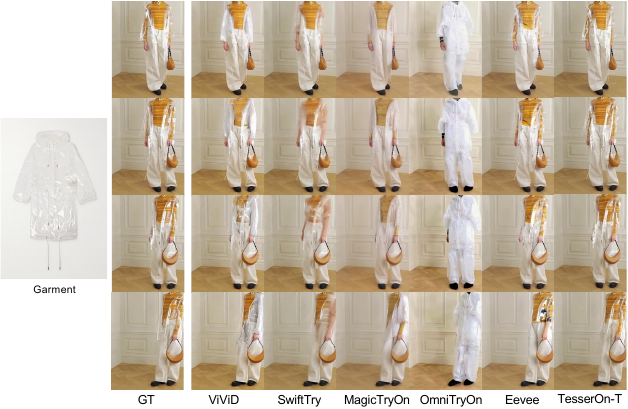}
    \caption{\textbf{Qualitative comparisons of TesserOn-Temporal (TesserOn-T) on our ViViD test set (paired).}
    Video virtual try-on results across consecutive frames, highlighting garment fidelity and temporal consistency.}
    \vspace{-3mm}
    \label{fig:video_vivid_qual}
\end{figure}

\subsection{Monocular Video Virtual Try-On}
\label{sec:exp_mono_video}

\subsubsection{Experimental Setup}
\label{sec:exp_video_setup}

\noindent\textbf{Datasets and Metrics.}
We evaluate TesserOn-Temporal on ViViD~\cite{vivid} and one frontal camera of MV-Fashion~\cite{mvfashion} (following the split and metrics in \cref{sec:exp_full_setup}). In this monocular setting, TesserOn-Temporal omits NCS-PosMap conditioning. On ViViD, we train on the standard split and evaluate on a length-stratified subset of 200 test clips (16--408 frames) to test long-horizon generation beyond the fixed 64-frame ViViD-S subset (details in Supp.).

\noindent\textbf{Baselines.}
We compare against ViViD~\cite{vivid}, SwiftTry~\cite{swifttry}, Eevee~\cite{eevee}, MagicTryOn~\cite{magictryon}, and OmniTryOn~\cite{omnitryon} on the 200-clip ViViD test set using their released checkpoints, and retrain SwiftTry and Eevee on MV-Fashion (the only baselines with public training code).

\subsubsection{Quantitative Results}
\label{sec:exp_video_quant}

% \noindent\textbf{Comparison with Existing Methods.}
% As shown in \cref{tab:mono_video_quant}, TesserOn-Temporal achieves the best performance across all five paired metrics on both ViViD and MV-Fashion. On ViViD, it attains an SSIM of 0.939 and an LPIPS of 0.038, while reducing VFID-I, VFID-R, and FVD to 4.331, 0.109, and 46.973, respectively. Compared with the strongest competing results, these correspond to reductions of 40.1\%, 47.3\%, and 37.0\% in video distribution distances. On MV-Fashion, TesserOn-Temporal similarly outperforms the retrained baselines, reducing FVD from 59.248 to 22.793 and LPIPS from 0.065 to 0.027. These results demonstrate strong reconstruction fidelity and video generation quality across both datasets.
\noindent\textbf{Comparison with Existing Methods.}
In \cref{tab:mono_video_quant}, TesserOn-Temporal achieves the best performance across all metrics on both ViViD and MV-Fashion. 
% On ViViD, it reaches $0.939$ SSIM and $0.038$ LPIPS while lowering VFID-I, VFID-R, and FVD by $40.1\%$, $47.3\%$, and $37.0\%$ over the strongest baseline ($4.331$, $0.109$, and $46.973$). 
On ViViD, TesserOn-Temporal reduces VFID-I from 7.230 to 4.331 and VFID-R from 0.207 to 0.109 relative to Eevee, and FVD from 74.557 to 46.973 relative to OmniTryOn.
On MV-Fashion, it similarly reduces FVD from $59.248$ to $22.793$ and LPIPS from $0.065$ to $0.027$.

% \noindent\textbf{Ablation Study.}
% We analyze the key temporal modeling components on ViViD in \cref{tab:temporal_ablation}. Removing noisy conditioning increases FVD from 46.973 to 55.612, supporting its role in improving robustness to autoregressive context errors. Without AWFM, reconstruction and video quality consistently deteriorate, highlighting the importance of region-aware flow supervision. Reducing the temporal unit size to one frame degrades performance despite retaining historical conditioning, while removing temporal history produces the largest deterioration, increasing FVD to 73.658. Together, these results support the complementary roles of intra-unit joint frame modeling and inter-unit historical conditioning in maintaining temporal coherence.
\noindent\textbf{Ablation Study.}
In \cref{tab:temporal_ablation}, removing noisy conditioning raises FVD from $46.973$ to $55.612$, confirming its role against autoregressive drift, while removing AWFM degrades all metrics ($59.750$ FVD). Reducing the unit size to one frame ($58.769$ FVD) or removing temporal history ($73.658$ FVD) causes severe degradation, validating joint four-frame modeling and historical conditioning.

\subsubsection{Qualitative Results}
\label{sec:exp_video_qual}

% \begin{figure}[t]
%     \centering
%     \includegraphics[width=\columnwidth]{fig/442_mvf_quali.png}
%     \caption{\textbf{Qualitative comparisons on MV-Fashion.}
%     Paired (left) and unpaired (right) video virtual try-on results across consecutive frames.}
%     \label{fig:video_mvf_qual}
% \end{figure}
As shown in \cref{fig:video_vivid_qual}, TesserOn-Temporal preserves fine-grained garment details across consecutive frames, maintaining the transparency, sheen, and temporal continuity of the translucent raincoat.

%% file: table/4_tesseron_quanti.tex
\begin{table*}[t]
    \centering
    \caption{\textbf{Quantitative comparison on synchronized multi-view video VTON.}
    We evaluate reconstruction fidelity, video quality, and structural consistency across VTON and novel views under paired and unpaired settings. TesserOn-Spatial generates individual frames independently for video-level evaluation. Dashes indicate inapplicable evaluations.}
    \label{tab:mv_video_quant}
    \setlength{\tabcolsep}{2.5pt}
    \renewcommand{\arraystretch}{1.15}
    \resizebox{\textwidth}{!}{
    \begin{tabular}{l|cccccc|cccccc|ccc|ccc}
        \toprule
        \multirow{3}{*}{Method}
        & \multicolumn{12}{c|}{Paired}
        & \multicolumn{6}{c}{Unpaired} \\
        \cmidrule(lr){2-13}
        \cmidrule(lr){14-19}

        & \multicolumn{6}{c|}{VTON View}
        & \multicolumn{6}{c|}{Novel View}
        & \multicolumn{3}{c|}{VTON View}
        & \multicolumn{3}{c}{Novel View} \\
        \cmidrule(lr){2-7}
        \cmidrule(lr){8-13}
        \cmidrule(lr){14-16}
        \cmidrule(lr){17-19}

        & SSIM $\uparrow$
        & LPIPS $\downarrow$
        & VFID-I $\downarrow$
        & VFID-R $\downarrow$
        & FVD $\downarrow$
        & PCK@0.05 $\uparrow$

        & SSIM $\uparrow$
        & LPIPS $\downarrow$
        & VFID-I $\downarrow$
        & VFID-R $\downarrow$
        & FVD $\downarrow$
        & PCK@0.05 $\uparrow$

        & VFID-I $\downarrow$
        & VFID-R $\downarrow$
        & PCK@0.05 $\uparrow$

        & VFID-I $\downarrow$
        & VFID-R $\downarrow$
        & PCK@0.05 $\uparrow$ \\
        \midrule

        TesserOn-Temporal
        & 0.893 & 0.027 & 1.206 & 0.048 & 22.793 & 0.884
        & - & - & - & - & - & -
        & 11.720 & 0.387 & 0.826
        & - & - & - \\

        TesserOn-Spatial
        & 0.941 & 0.047 & 18.078 & 6.161 & 331.025 & \textbf{0.973}
        & \textbf{0.906} & 0.071 & 17.804 & 6.236 & 278.513 & \textbf{0.947}
        & 22.614 & 7.433 & \textbf{0.938}
        & 19.174 & 6.385 & \textbf{0.931}\\

        Eevee + MV-Adapter
        & 0.834 & 0.065 & 5.935 & 0.134  & 59.248 & 0.898
        & 0.792 & 0.112 & 26.102 & 5.111 & 456.025 & 0.835
        & 16.087 & 0.509 & 0.864
        & 30.633 & 4.233 & 0.843 \\

        \midrule
        \textbf{TesserOn (Ours)}
        & \textbf{0.946} & \textbf{0.024} & \textbf{1.190} & \textbf{0.045} & \textbf{20.476} & 0.957
        & \textbf{0.906} & \textbf{0.055} & \textbf{3.942} & \textbf{0.133} & \textbf{29.745} & 0.930
        & \textbf{10.820} & \textbf{0.344} & 0.918
        & \textbf{12.535} & \textbf{0.557} & 0.918\\
        \bottomrule
    \end{tabular}
    }
\end{table*}

%% file: table/4_tesseron_s_tables.tex
\begin{table}[t]
    \centering
    \caption{Single Frame Multi-View VTON comparison against the FitDiT + MV-Adapter cascade. Bold denotes the better result between the two methods on each corresponding metric.}
    \vspace{-3mm}
    \label{tab:dynamic_comparison}
    \small
    \setlength{\tabcolsep}{5pt}
    \resizebox{\columnwidth}{!}{%
    \begin{tabular}{llcccccc}
        \toprule
        \multirow{2}{*}{Shot}
        & \multirow{2}{*}{View}
        & \multicolumn{3}{c}{FitDiT + MV-Adapter}
        & \multicolumn{3}{c}{TesserOn-Spatial} \\
        \cmidrule(lr){3-5}
        \cmidrule(lr){6-8}
        & & SSIM$\uparrow$
        & LPIPS$\downarrow$
        & PCK@0.05$\uparrow$
        & SSIM$\uparrow$
        & LPIPS$\downarrow$
        & PCK@0.05$\uparrow$ \\
        \midrule
        \multirow{2}{*}{Init}
        & VTON view
        & 0.929 & 0.059 & 0.929
        & \textbf{0.941} & \textbf{0.047} & \textbf{0.973} \\
        & Novel views
        & 0.894 & 0.090 & 0.902
        & \textbf{0.906} & \textbf{0.071} & \textbf{0.947} \\
        \midrule
        \multirow{2}{*}{Rollout $360^\circ$}
        & Novel views$\dagger$
        & 0.900 & 0.083 & 0.907
        & \textbf{0.915} & \textbf{0.058} & \textbf{0.947} \\ 
        & Novel views
        & 0.891 & 0.109 & 0.862
        & \textbf{0.904} & \textbf{0.078} & \textbf{0.940} \\
        \midrule
        \multicolumn{8}{l}{\scriptsize $\dagger$ Continuation passes conditioned on ground-truth reference views.} \\
        \bottomrule
    \end{tabular}}
\end{table}

\begin{table}[htpb]
  \centering
  \caption{Ablation study of multi-view component on TesserOn-Spatial in Single Frame Multi-View VTON setting.}
  \vspace{-3mm}
  \label{tab:fidelity-pose}
  \small
  \setlength{\tabcolsep}{3pt}
  \resizebox{\columnwidth}{!}{%
  \begin{tabular}{@{}lcccccc@{}}
    \toprule
    & \multicolumn{3}{c}{VTON view}
    & \multicolumn{3}{c}{Novel views} \\
    \cmidrule(lr){2-4}
    \cmidrule(lr){5-7}
    Method
    & SSIM$\uparrow$
    & LPIPS$\downarrow$ & PCK@0.05$\uparrow$
    & SSIM$\uparrow$
    & LPIPS$\downarrow$ & PCK@0.05$\uparrow$ \\
    \midrule
    % Baseline w/o Gridding %\textit{pending}
    % & -- & -- & --
    % & -- & -- & -- \\
    Baseline-B (OpenPose)
    & 0.936 & 0.056 & 0.961
    & 0.892 & 0.092 & 0.896 \\
    B + NCS-PosMap %\textit{finish, yet eval}
    & 0.940 & {0.048} & \textbf{0.975}
    & 0.905 & 0.074 & 0.943 \\
    \quad + View-attn %\textit{running}
    & 0.939 & 0.051 & 0.968
    & 0.900 & 0.079 & 0.933 \\
    \quad + Pose-attn % \textit{restart}
    & 0.937 & 0.057 & 0.961
    & 0.899 & 0.086 & 0.916 \\ 
    \quad + Pose-attn + View-attn %\textit{rerun}
    & \textbf{0.941} & \textbf{0.047} & {0.973}
    & \textbf{0.906} & \textbf{0.071} & \textbf{0.947} \\
    % \quad + Pose-attn + View-attn + AWFM
    % & -- & -- & -- & --
    % & -- & -- & -- & -- \\
    % 0.9394/0.9392 - 0.0486/0.0491 - 0.9059/0.9047 - 0.0711/0.0739
    \bottomrule
  \end{tabular}}
\end{table}

%% file: table/4_video_quanti.tex
\begin{table*}[htbp]
    \centering
    \caption{\textbf{Quantitative comparison on monocular video virtual try-on.}
    We evaluate video quality and reconstruction fidelity on our ViViD length-stratified subset and MV-Fashion under paired and unpaired settings.}
    \vspace{-3mm}
    \label{tab:mono_video_quant}
    \setlength{\tabcolsep}{3pt}
    \renewcommand{\arraystretch}{1.15}
    \resizebox{\textwidth}{!}{
    \begin{tabular}{l|ccccc|ccc|ccccc|ccc}
        \toprule
        \multirow{3}{*}{Method}
        & \multicolumn{8}{c|}{ViViD}
        & \multicolumn{8}{c}{MV-Fashion} \\
        \cmidrule(lr){2-9}
        \cmidrule(lr){10-17}
        & \multicolumn{5}{c|}{Paired}
        & \multicolumn{3}{c|}{Unpaired}
        & \multicolumn{5}{c|}{Paired}
        & \multicolumn{3}{c}{Unpaired} \\
        \cmidrule(lr){2-6}
        \cmidrule(lr){7-9}
        \cmidrule(lr){10-14}
        \cmidrule(lr){15-17}
        & SSIM $\uparrow$
        & LPIPS $\downarrow$
        & VFID-I $\downarrow$
        & VFID-R $\downarrow$
        & FVD $\downarrow$
        & VFID-I $\downarrow$
        & VFID-R $\downarrow$
        & FVD $\downarrow$
        & SSIM $\uparrow$
        & LPIPS $\downarrow$
        & VFID-I $\downarrow$
        & VFID-R $\downarrow$
        & FVD $\downarrow$
        & VFID-I $\downarrow$
        & VFID-R $\downarrow$
        & FVD $\downarrow$ \\
        \midrule

        ViViD~\cite{vivid}
        & 0.863 & 0.124 & 9.621 & 0.427 & 194.363
        & 23.941 & 0.857 & 448.178
        & - & - & - & - & -
        & - & - & - \\

        SwiftTry~\cite{swifttry}
        & 0.861 & 0.126 & 10.782 & 0.943 & 208.247
        & 22.941 & 1.082 & 431.855
        & 0.830 & 0.070 & 7.283 & 0.054 & 101.351
        & 17.490 & 0.617 & 269.907 \\

        MagicTryOn~\cite{magictryon}
        & 0.875 & 0.068 & 9.493 & 0.267 & 79.345
        & 24.329 & 1.959 & 452.097
        & - & - & - & - & -
        & - & - & - \\       

        OmniTryOn~\cite{omnitryon}
        & 0.892 & 0.066 & 10.645 & 0.215 & 74.557
        & 39.217 & 2.013 & 718.790
        & - & - & - & - & -
        & - & - & - \\

        Eevee~\cite{eevee}
        & 0.888 & 0.063 & 7.230 & 0.207 & 86.916
        & 8.670 & 0.494 & 118.472
        & 0.834 & 0.065 & 5.935 & 0.134 & 59.248
        & 16.087 & 0.509 & 219.530 \\

        \midrule
        \textbf{TesserOn-Temporal}
        & \textbf{0.939} & \textbf{0.038} & \textbf{4.331} & \textbf{0.109} & \textbf{46.973} 
        & \textbf{6.291} & \textbf{0.403} & \textbf{76.548}
        & \textbf{0.893} & \textbf{0.027} & \textbf{1.206} & \textbf{0.048} & \textbf{22.793}
        & \textbf{11.720} & \textbf{0.387} & \textbf{175.007}\\
        \bottomrule
    \end{tabular}
    }
\end{table*}

%% file: table/4_video_ablation.tex
\begin{table}[htpb]
    \centering
    \caption{\textbf{Ablation study of TesserOn-Temporal on ViViD (paired).}
    We evaluate the effects of noisy conditioning, area-weighted supervision, temporal unit size, and historical context.}
    \vspace{-3mm}
    \label{tab:temporal_ablation}
    \setlength{\tabcolsep}{3pt}
    \renewcommand{\arraystretch}{1.15}
    \resizebox{\columnwidth}{!}{
    \begin{tabular}{lccccc}
        \toprule
        Method
        & SSIM $\uparrow$
        & LPIPS $\downarrow$
        & VFID-I $\downarrow$
        & VFID-R $\downarrow$
        & FVD $\downarrow$ \\
        \midrule
        w/o Noisy Conditioning
        & 0.925 & 0.043 & 6.207 & 0.154 & 55.612\\

        w/o AWFM
        & 0.914 & 0.052 & 6.804 & 0.166 & 59.750\\

        Unit Size $=1$
        & 0.928 & 0.045 & 5.714 & 0.133 & 58.769\\

        w/o Temporal History
        & 0.893 & 0.071 & 8.636 & 0.194 & 73.658\\

        \midrule
        \textbf{TesserOn-Temporal}
        & \textbf{0.939} & \textbf{0.038} & \textbf{4.331} & \textbf{0.109} & \textbf{46.973} \\
        \bottomrule
    \end{tabular}
    }
\end{table}

%% file: sec/5_conclusion.tex
\section{Conclusion}
\label{sec:conclusion}

We presented TesserOn, a unified framework for synchronized multi-view video virtual try-on. Its view--time canvas couples observed-view garment editing with novel-view synthesis in a pretrained image DiT. NCS-PosMap provides dense body conditioning and guides structured cross-view attention, while role-conditioned training with noise-perturbed context enables progressive rollout across time and viewpoints. Experiments show its effectiveness in joint generation and its spatial and temporal specializations.

\noindent\textbf{Limitations.}
Although temporal rollout maintains bounded activation memory, diffusion sampling makes inference cost grow with video length and spatial passes. Accelerating generation is an important direction for future work.

\FloatBarrier

% \section*{LLM Usage Statement}
% Claude, Gemini and ChatGPT were used as a writing assistant for this manuscript: to restructure and rephrase text drafted by the authors (abstract, introduction, related work, method, and conclusion), to proofread the manuscript for errors and inconsistencies, and to help identify related publications. The research ideas, the method, the implementation, the experiments, and all reported results are the work of the authors. The authors checked all text and references and take full responsibility for the content of the paper.

% \FloatBarrier

%% file: sec/X_suppl.tex
\clearpage
\setcounter{page}{1}
\setcounter{section}{0}
\renewcommand{\thesection}{\Alph{section}}
\maketitlesupplementary

In this supplementary material, we provide full implementation, dataset, and evaluation protocols (Sec.~\ref{supp:impl}), quantitative rollout stability analyses across time and viewpoints (Sec.~\ref{supp:rollout}), qualitative ablation studies and an analysis of Structured Cross-View Attention (Sec.~\ref{supp:ablations}), and expanded qualitative comparisons (Sec.~\ref{supp:qual}).

% ============================================================================
\section{Implementation and Evaluation Details}
\label{supp:impl}
% ============================================================================

\subsection{Architecture, Resolution, and Training Setup}
\label{supp:arch}
% TODO (P0 - Sec. 4.1): Fill in exact cell resolution HxW, canvas size 2Hx4W, and window token count.
TesserOn adapts FLUX.1-Fill-dev using a single rank-256 LoRA ($\alpha=256$) applied to attention projections, with frozen FLUX.1-Redux-dev garment semantics $C_{\text{ctx}}$ and VAE texture prefix $G$. Each view slot $S_{t,v} = [p_{t,v} \mid c_{t,v}]$ uses a per-cell resolution of $H \times W = \text{512} \times \text{384}$, forming a $2H \times 4W = \text{1024} \times \text{1536}$ canvas per frame and a total sequence length of $49920$ tokens per 8-frame window.
During 15 training epochs, the initialization pattern \texttt{VNNN} is sampled with probability $0.5$, while the remaining $0.5$ probability is distributed uniformly across all six continuation patterns with a known reference in Slot~0 (\texttt{KNNN}, \texttt{KKNN}, \texttt{KKKN}, \texttt{KNNK}, \texttt{KKNK}, and \texttt{KNKK}). Temporal history is dropped ($\mathcal{H}_n^{mv}=0$) with probability $0.03$, and context images ($K$ views and history frames) are perturbed with Gaussian noise ($\sigma = 0.1$) before VAE encoding with probability $0.8$. In Table~5 of the main paper, \textit{w/o AWFM} removes area weighting $w_u$ from the flow-matching loss and retains the cosine term ($\lambda_{\mathrm{cos}}=0.2$).

\subsection{Inference Cost}
\label{supp:runtime}
On a single NVIDIA RTX 6000 Ada GPU using 4-bit NF4 Transformer weights and BF16 computation with 50 denoising steps, a single canvas pass (4 views + 2 units at the resolution of 512$\times$384 for each view tile) takes 487\,s and consumes 30.4\,GB peak VRAM. Because multi-view and temporal rollouts execute identical canvas passes sequentially, peak memory remains constant while total wall-clock time scales linearly with the number of passes (e.g., $4\lceil T/4\rceil$ sampling runs for a 10-view, $T$-frame clip with four spatial passes per temporal unit under the default 2-camera overlap).

\subsection{Dataset Splits and Evaluation Protocols}
\label{supp:protocols}
\begin{figure}[h]
\centering
\includegraphics[width=\linewidth]{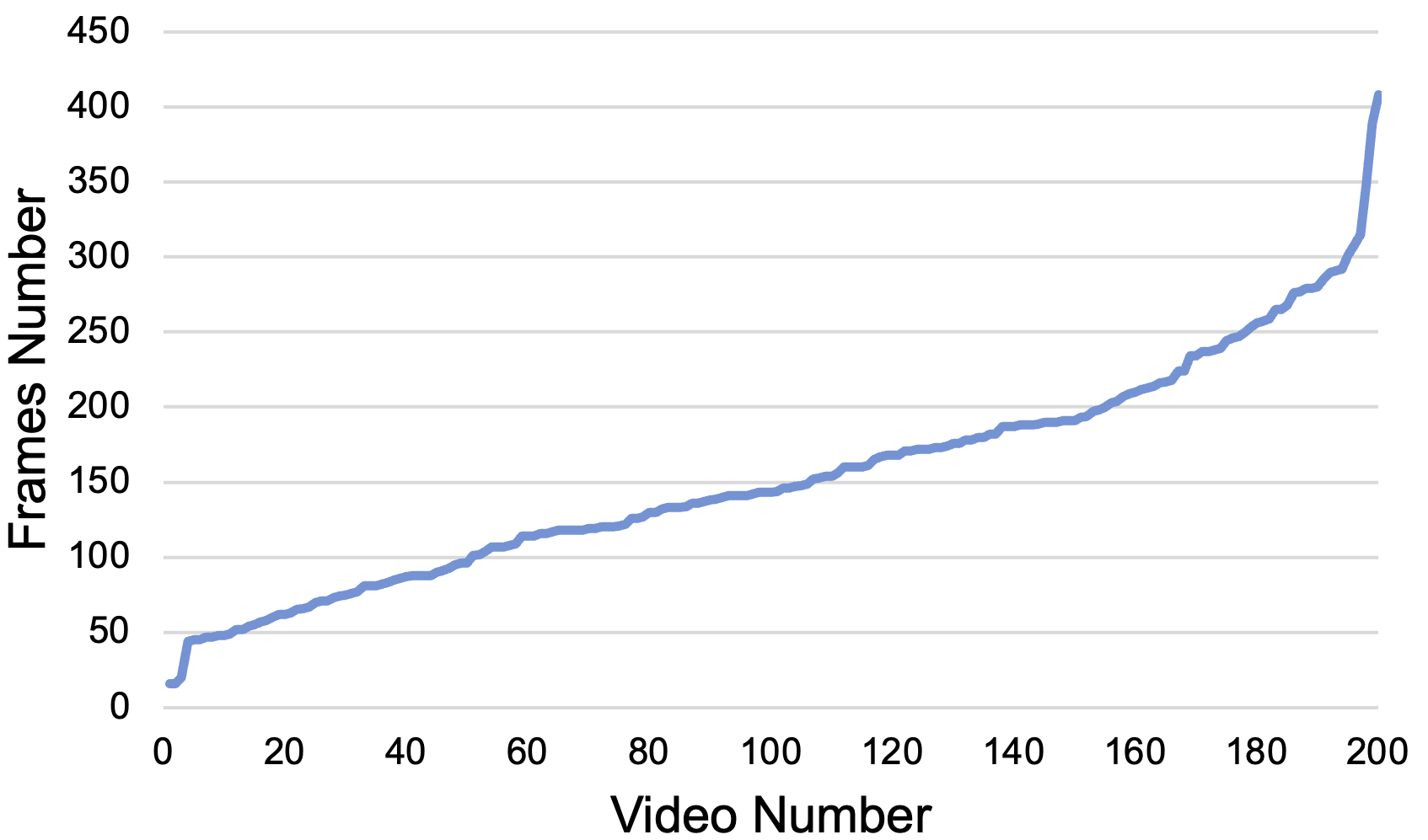}
\caption{\textbf{ViViD length-stratified test subset.} Distribution of sequence lengths across the 200 evaluation clips.}
\label{fig:supp_vivid_hist}
\end{figure}

% TODO (P0 - Sec. 4.2.1 & 4.4.1): MV-Fashion subject/session split, garment overlap, baseline retraining note, and ViViD 200-clip histogram.
\paragraph{Datasets and Splits.} On MV-Fashion, our 3,959 training clips and 491 testing clips are strictly disjoint across subjects, recording sessions, and garments—ensuring that every test subject is unseen during training. On ViViD, we evaluate long-horizon temporal stability on a length-stratified subset of 200 test clips spanning 16--408 frames, extending beyond the fixed 64-frame ViViD-S benchmark (frame-length distribution shown in Fig.~\ref{fig:supp_vivid_hist}). For monocular evaluation on MV-Fashion (Table~4 of the main paper), we retrain all baselines with publicly available training code (SwiftTry and Eevee) under identical protocols, while evaluating checkpoint-only baselines (ViViD, MagicTryOn, OmniTryOn) in their native ViViD domain to avoid confounding domain-shift penalties.

\paragraph{2D/Video Metrics}
% TODO (P0 - Sec. 4.2.1 & 4.3.1): Define SSIM, LPIPS, VFID-I, VFID-R, FVD, 2D PCK@0.05, variable-length handling, and 3D recon (Chamfer / Volume IoU).
We compute SSIM, LPIPS, VFID-I, VFID-R, FVD, and 2D PCK@0.05, reporting the source VTON view separately from the novel views. Frame-wise metrics are averaged across frames and views, while VFID and FVD are computed from pooled video samples across cameras for each evaluation group. Using dataset-provided per-frame SMPL-H meshes on MV-Fashion provides a controlled evaluation that isolates generative try-on fidelity from upstream monocular 3D human mesh recovery noise. 

\paragraph{3D Reconstruction Protocol.}
For each method, we reconstruct the 10 generated views of each frame using the same pipeline. OpenSfM~\cite{opensfm} extracts Root–HaHoG features, matches them with symmetric FLANN matching\cite{flann}, and triangulates tracks after calibrated epipolar filtering. We keep the camera intrinsics and extrinsics fixed. OpenMVS~\cite{openmvs} then performs dense reconstruction with two–view fusion and extracts a mesh. We apply the same pipeline to the corresponding 10 captured views to obtain the reference point cloud and mesh. All comparisons use the calibrated rig’s coordinate frame and native millimeter scale.
We report directed Chamfer distance as the mean Euclidean distance from each predicted point to its nearest reference point. For watertight mesh pairs, we estimate volume IoU on a shared isotropic voxel grid with 128 cells along the longest axis of the joint bounding box.

\subsection{NCS-PosMap Rendering Details}
\label{supp:ncs_posmap}
\begin{figure}[t]
    \centering
    \includegraphics[width=\linewidth]{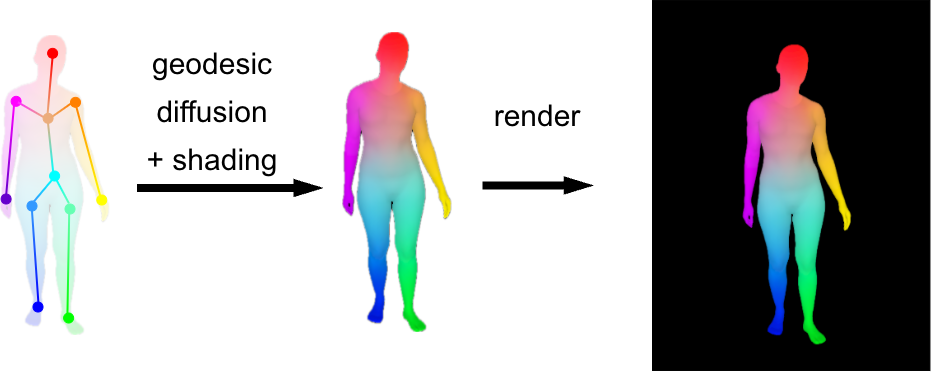}
    \caption{\textbf{NCS-PosMap construction.} Eleven anatomical anchor groups (left) are diffused across the canonical 3D mesh surface via shortest-path geodesic distances and modulated by camera-space normal shading with the neutral face unshaded (center). The resulting pre-shaded 3D mesh is then rasterized onto a black background to produce the final NCS-PosMap (right).}
    \label{fig:supp_ncs_posmap}
\end{figure}

To construct NCS-PosMap (Sec.~3.2 of the main paper), we place 11 anatomical anchor groups on the canonical rest-pose mesh—head, upper torso, pelvis, and left/right upper arms, hands, thighs, and feet—using front/back surface vertex pairs on the torso and limbs so colors remain consistent across front and back views (\cref{fig:supp_ncs_posmap}). Each anchor group is assigned a distinct hue-wheel RGB color. Treating mesh edges weighted by Euclidean length as a graph, we compute shortest-path geodesic distances via Dijkstra's algorithm and blend anchor colors per vertex with a normalized Gaussian kernel of bandwidth $0.22\times$ the median pairwise geodesic distance between anchors. These pose-invariant base colors are transferred to every posed frame by vertex index. For each target camera view, smooth posed vertex normals are transformed into camera space and shaded by a single scalar $s = 0.42 + 0.58\,d$, where $d$ is the weighted Lambertian diffuse response from three fixed camera-space probe lights (frontal and left/right fill with weights $0.55$, $0.25$, and $0.20$). Vertices in the neutral facial region are clamped to $s=1$ to preserve semantic color and silhouette without misleading facial shading. Finally, the vertex-colored mesh is rasterized with smooth interpolation using \texttt{pyrender}~\cite{pyrender} onto a black background and saved losslessly as PNG.

% ============================================================================
\section{Quantitative Rollout Analysis}
\label{supp:rollout}
% ============================================================================

\subsection{Spatial Camera-Overlap Ablation}
\label{supp:overlap}
% TODO (P0 - Sec. 3.6 - ALREADY COMPUTED): Insert completed numbers for 1-, 2-, and 3-camera overlaps.
Table~\ref{tab:supp_overlap} evaluates spatial rollout overlap across the 10-camera ring (Sec.~3.6 of the main paper). Increasing overlap from 1 camera (3 passes) to 2 cameras (4 passes, default) provides stronger cross-view context and improves novel-view fidelity, while 3-camera overlap (7 passes) yields diminishing returns relative to the $1.75\times$ increase in inference passes.

\begin{table}[h]
\centering
\caption{\textbf{Spatial overlap ablation} across 10 cameras on MV-Fashion subset.}
\footnotesize
\label{tab:supp_overlap}
\begin{tabular}{lcccc}
\toprule
Overlap & Passes & SSIM $\uparrow$ & LPIPS $\downarrow$ & PCK@0.05 $\uparrow$ \\
\midrule
1 camera  & 3 & 0.89309 & 0.08806 & 0.93629 \\
2 cameras (Default) & 4 & \textbf{0.89394} & 0.08610 & \textbf{0.93919} \\
3 cameras & 7 & 0.89361 & \textbf{0.08586} & 0.93366 \\
\bottomrule
\end{tabular}
\end{table}

\subsection{Per-Frame Temporal Stability}
\label{supp:per_frame}
\begin{figure*}[t]
\centering
\includegraphics[width=\linewidth]{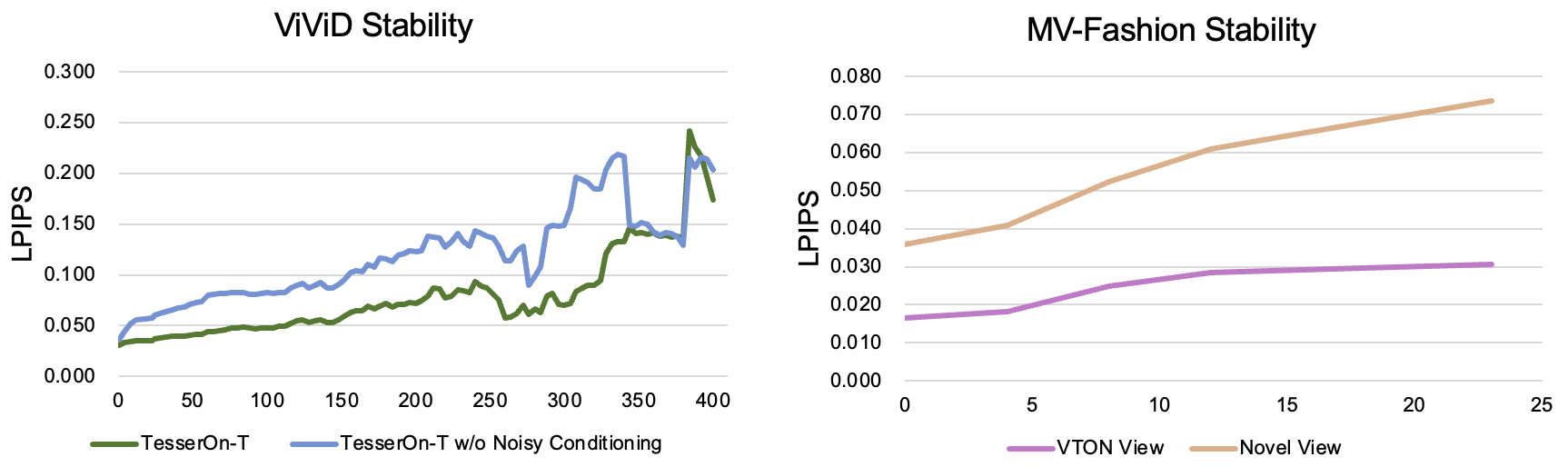}
\caption{\textbf{Per-frame temporal stability measured by LPIPS (lower is better).} Left: TesserOn-Temporal with and without noisy conditioning on ViViD. Right: LPIPS of TesserOn for the VTON and novel views on MV-Fashion over 24 frames.}

\label{fig:supp_per_frame} 
\end{figure*}

To examine temporal error accumulation, Fig.~\ref{fig:supp_per_frame} reports per-frame LPIPS over generated sequences. On ViViD (16--408 frames), TesserOn-Temporal generally maintains lower LPIPS than its variant without noisy conditioning, supporting the effectiveness of noise-perturbed context in mitigating autoregressive drift. On MV-Fashion (24 frames), we compare the observed VTON view and generated novel views. Novel-view LPIPS remains higher and increases more rapidly over time, reflecting the greater difficulty of synthesizing unobserved viewpoints.

% \subsection{Per-Viewpoint ($360^\circ$ Ring) Consistency}
% \label{supp:per_view}
% % TODO (P1): Plot C_1 -> C_10 2D metrics with pass boundaries marked.
% Figure~\ref{fig:supp_per_view} breaks down 2D fidelity (SSIM, LPIPS) and 2D pose accuracy (PCK@0.05) per camera ($C_1 \rightarrow C_{10}$), separating source-view editing ($C_1$) from novel-view synthesis ($C_2$--$C_{10}$) and marking the four spatial pass boundaries. Across passes and into the ring-closing views, TesserOn exhibits minimal degradation relative to the cascading baseline.

% \begin{figure}[h]
% \centering
% % \includegraphics[width=\linewidth]{figs/per_camera_ring.pdf}
% \fbox{\parbox{0.9\linewidth}{\centering\vspace{1.5cm}\textbf{[Placeholder: Per-Camera ($C_1 \rightarrow C_{10}$) 2D Quality Plot with Pass Boundaries]}\vspace{1.5cm}}}
% \caption{\textbf{Per-camera consistency across the $360^\circ$ ring.} Spatial pass boundaries are marked by vertical dashed lines.}
% \label{fig:supp_per_view}
% \end{figure}

% ============================================================================
% \section{Ablation Studies}
\section{Qualitative Spatial and Temporal Ablations}
\label{supp:ablations}

\begin{figure}[t]
\centering
\includegraphics[width=\linewidth]{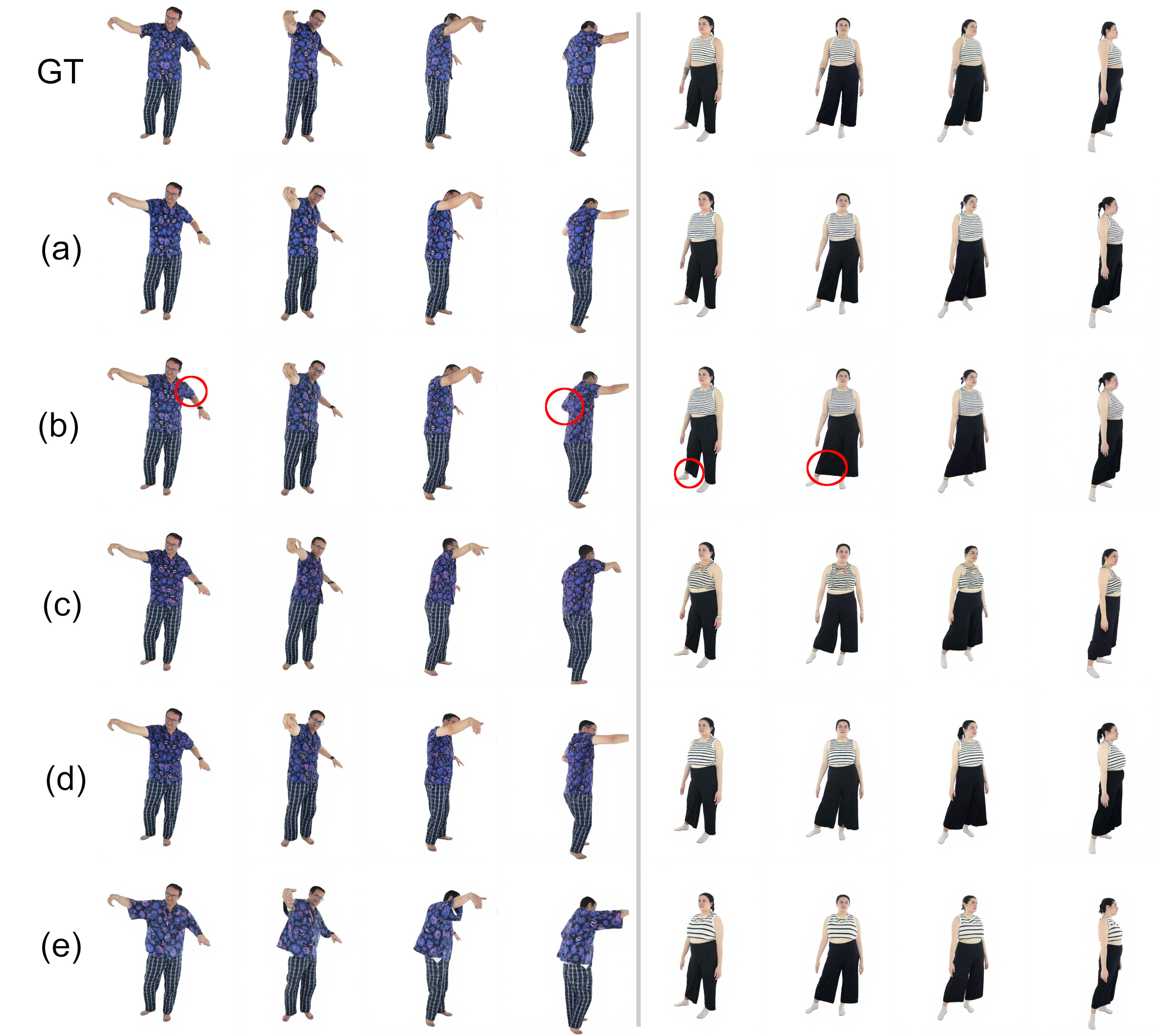}
\caption{\textbf{Qualitative spatial ablation on MV-Fashion.} Comparison across four viewpoints on two test subjects between ground truth (\textbf{GT}) and five configurations from Tab.~3 of the main paper built upon the OpenPose baseline (\textbf{B}): \textbf{(a)} B + NCS-PosMap + Pose-Attn + View-Attn (Full), \textbf{(b)} B + NCS-PosMap, \textbf{(c)} B, \textbf{(d)} B + NCS-PosMap + View-Attn, and \textbf{(e)} B + NCS-PosMap + Pose-Attn. Red circles in \textbf{(b)} highlight regions of cross-view inconsistency where B + NCS-PosMap falls short and the full model \textbf{(a)} improves.}
\label{fig:supp_ablation_spatial}
\end{figure}

\begin{figure}[t]
\centering
\includegraphics[width=\columnwidth]{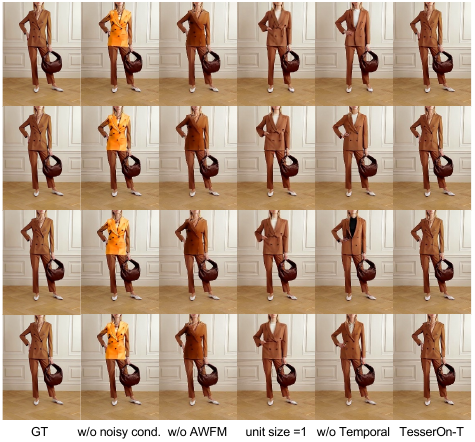}
\caption{\textbf{Qualitative temporal ablations on ViViD.} Four selected frames from a long video sequence (between frames 130--150) are arranged chronologically by row. Each row compares the ground truth, four ablated variants, and full TesserOn-Temporal at the same timestamp, while each row shows the temporal evolution of a single configuration.}

\label{fig:supp_ablation_temporal}
\end{figure}

% \subsection{Qualitative Spatial and Temporal Ablations}
% \label{supp:qual_ablations}
% CORE BULLET 2: Qualitative images for ablation studies (Spatial Sec 4.3.2 promised + Temporal Table 5).
\paragraph{Spatial Ablation Qualitative Results.}
Figure~\ref{fig:supp_ablation_spatial} presents qualitative comparisons for the spatial ablation in Tab.~3 of the main paper across four viewpoints for two test subjects. Compared with the OpenPose baseline~(c)---which struggles with 3D depth ordering and exhibits distorted arm poses and body proportions (e.g., the side and rear views of the left subject and torso proportions of the right subject)---adding NCS-PosMap conditioning~(b) resolves these global 3D pose and depth ambiguities, explaining the largest quantitative leap in Tab.~3. Nevertheless, B + NCS-PosMap still exhibits localized cross-view inconsistencies (highlighted by red circles in~(b)), such as a misaligned sleeve/arm artifact in the rear view of the left subject and a shifting, skirt-like trouser hem between views~1 and~2 of the right subject. Adding view-wise~(d) or pose-wise~(e) attention in isolation is suboptimal; in particular, pose-wise attention alone~(e) lacks the global reference pathway from view-wise attention and over-relies on local correspondences, producing noticeable garment scale drift (e.g., the overly loose, enlarged shirt and sleeves on the left subject). Combining both SCVA branches in the full model~(a) eliminates this scale drift and improves the localized cross-view inconsistencies left by~(b). Because these refinements operate on small local regions after NCS-PosMap has already fixed global pose and body geometry, their effect appears modest in full-image quantitative averages while visibly improving cross-view coherence.

\paragraph{Temporal Ablation Qualitative Results.}
Figure~\ref{fig:supp_ablation_temporal} provides qualitative comparisons corresponding to the temporal ablations in Table~5 of the main paper, using frames 130--150 of a ViViD video after multiple autoregressive generation steps. Without noisy conditioning, substantial appearance drift emerges over the rollout. Removing temporal history introduces visible discontinuities across units, while removing AWFM causes garment color shifts. In contrast, the full TesserOn-Temporal better preserves garment appearance and temporal consistency over extended generation.

% ============================================================================
\section{Expanded Qualitative Comparisons}
\label{supp:qual}

\begin{figure*}[t]
\centering
\includegraphics[width=\linewidth]{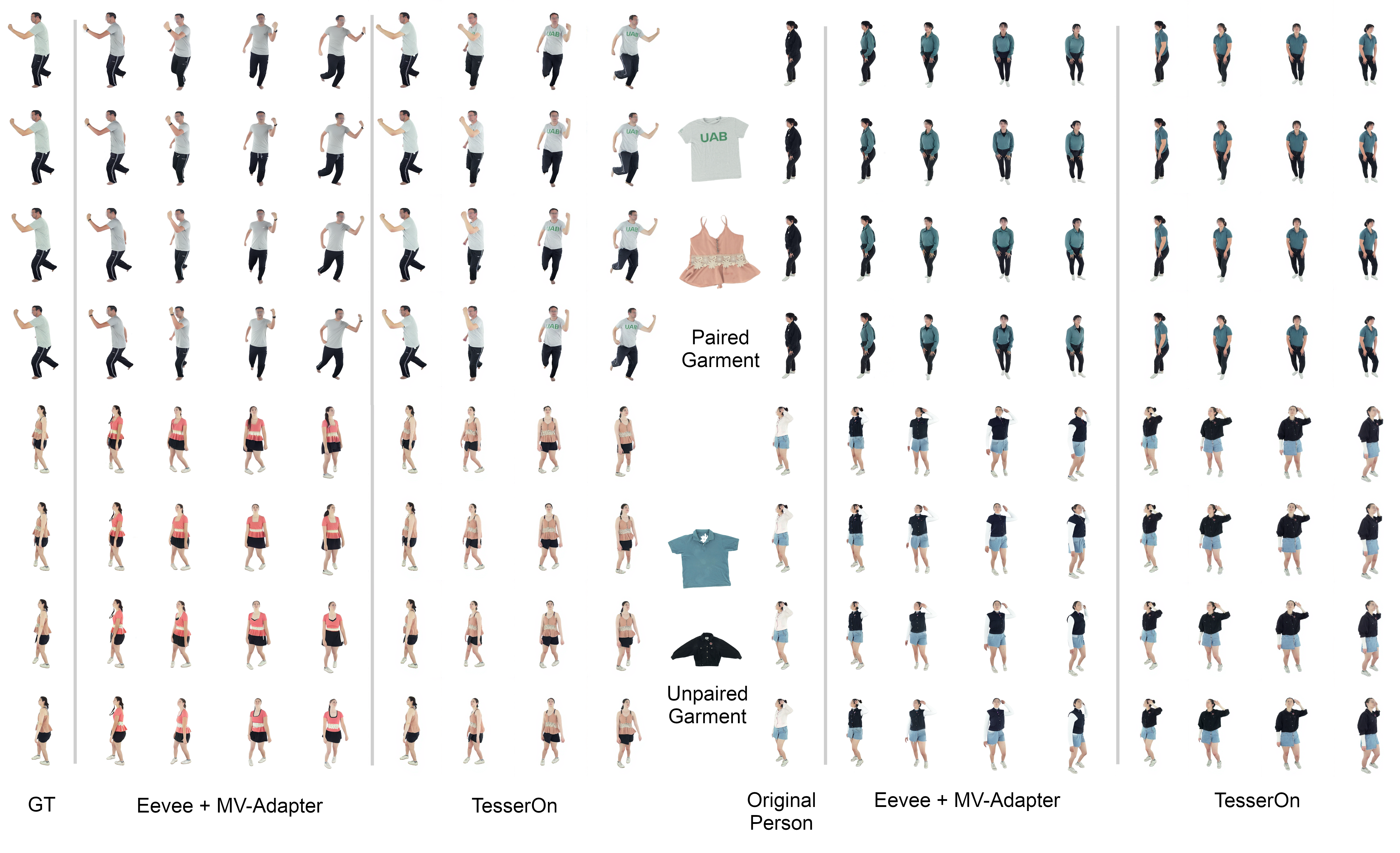}
\caption{\textbf{Expanded multi-view video VTON comparisons on MV-Fashion.} Paired (left) and unpaired (right) results comparing TesserOn with Eevee + MV-Adapter, with target garments shown in the center. Each sequence spans four rows ordered chronologically by frame, with columns showing the ground-truth (GT) or original person view followed by four synchronized viewpoints per method. Zoom in for garment details and cross-view consistency.}

\label{fig:supp_qual_mvvideo}
\end{figure*}

\begin{figure*}[t]
\centering
\includegraphics[width=\linewidth]{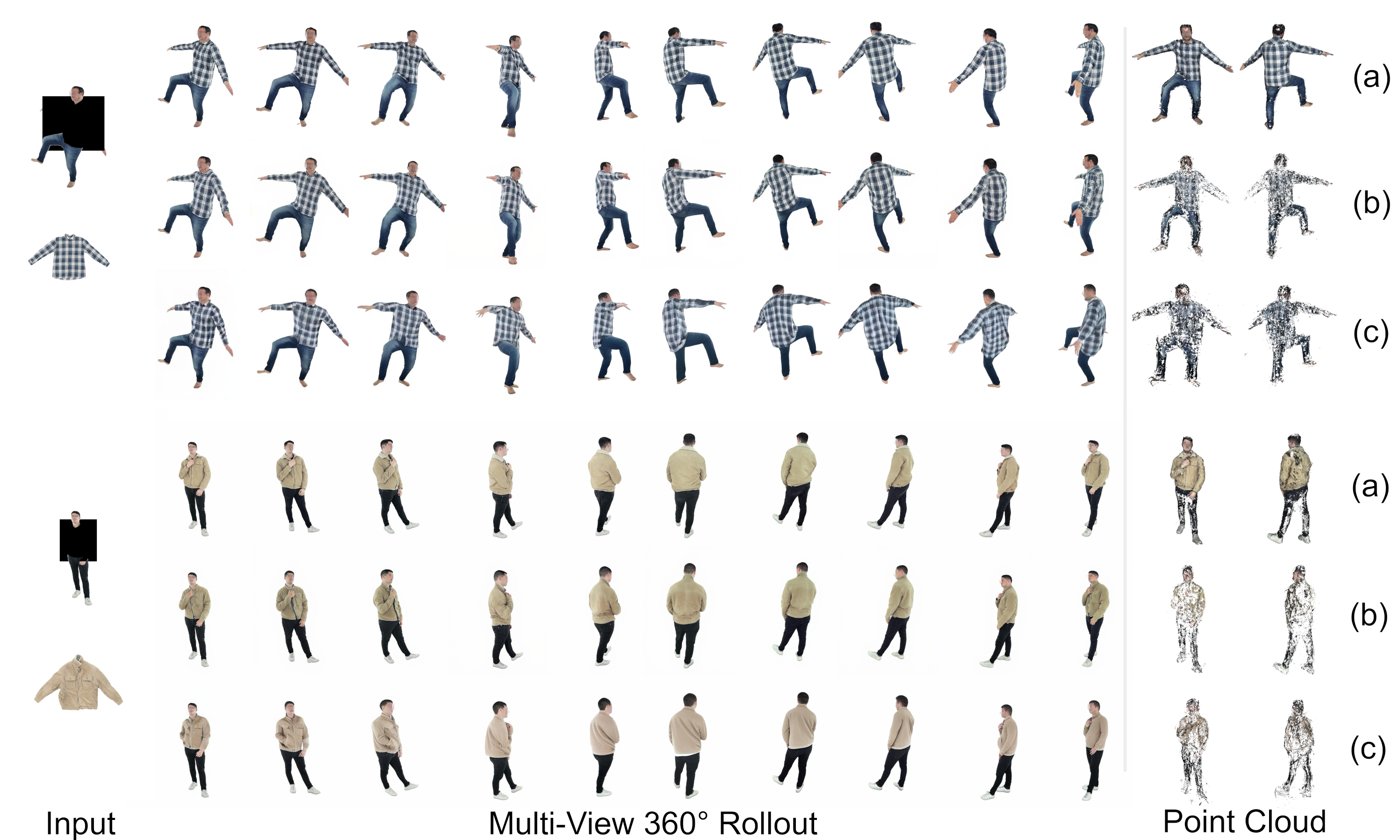}
\caption{\textbf{Expanded 360$^\circ$ multi-view image VTON comparisons on MV-Fashion.} Ten-view rollout results and reconstructed 3D point clouds for (a) ground truth (GT), (b) TesserOn-Spatial, and (c) FitDiT + MV-Adapter. Zoom in for garment details and geometric consistency.}
\label{fig:supp_qual_mvimage}
\end{figure*}

\begin{figure*}[t]
\centering
\includegraphics[width=\linewidth]{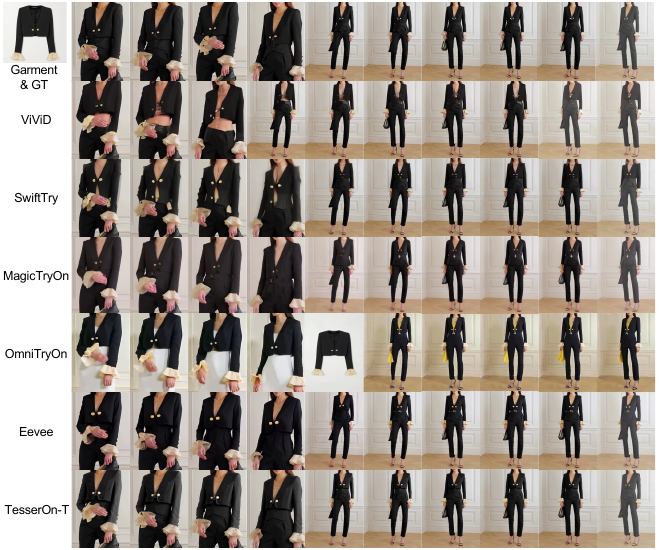}
\caption{\textbf{Expanded paired monocular video VTON comparisons on ViViD.} Comparison of TesserOn-Temporal (TesserOn-T) with existing methods across consecutive frames.}
\label{fig:supp_qual_mono}
\end{figure*}

\begin{figure*}[t]
\centering
\includegraphics[width=\linewidth]{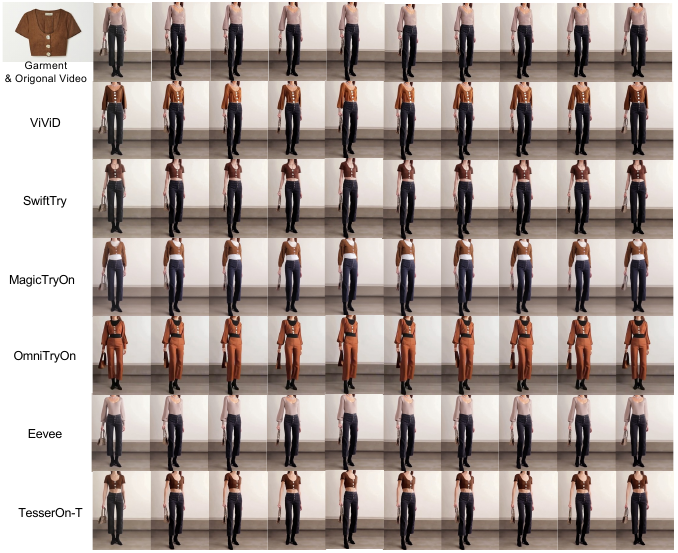}
\caption{\textbf{Expanded unpaired monocular video VTON comparisons on ViViD.} Comparison of TesserOn-Temporal with existing methods across consecutive frames.}
\label{fig:supp_qual_mono_up}
\end{figure*}

Figures~\ref{fig:supp_qual_mvvideo}, ~\ref{fig:supp_qual_mvimage}, ~\ref{fig:supp_qual_mono}, and~\ref{fig:supp_qual_mono_up} show expanded qualitative comparisons across synchronized multi-view video VTON (vs.\ Eevee + MV-Adapter, paired and unpaired), static multi-view VTON with reconstructed 3D point clouds (vs.\ FitDiT + MV-Adapter), and paired and unpaired monocular video VTON on ViViD (vs.\ ViViD, SwiftTry, MagicTryOn, OmniTryOn, and Eevee). 

In Fig.~\ref{fig:supp_qual_mvvideo}, TesserOn preserves the ``UAB'' lettering and delicate lace details in the paired examples. In the unpaired example, it also retains the jacket logo and generates complete sleeves, whereas the cascaded Eevee + MV-Adapter baseline fails to reconstruct the sleeves. Figure~\ref{fig:supp_qual_mvimage} further demonstrates that TesserOn-Spatial better maintains pose consistency and garment details across the full 10-view, $360^\circ$ rollout.

For monocular video VTON, Fig.~\ref{fig:supp_qual_mono} presents a challenging sequence containing two distinct camera shots. TesserOn-Temporal maintains garment consistency across the shot transition, including the positions and sizes of two buttons over time, while competing methods exhibit noticeable inconsistencies. In the unpaired example (Fig.~\ref{fig:supp_qual_mono_up}), replacing a long-sleeved garment with a short-sleeved target requires synthesizing previously occluded arm regions. Several baselines retain incorrect long sleeves or fail to generate plausible results, whereas TesserOn-Temporal reconstructs the exposed arms while preserving the target garment appearance. This example highlights the model's ability to synthesize regions beyond the original garment, consistent with the flexibility encouraged by box-mask training.

